%% file: main.tex
\pdfoutput=1
\ifdefined\pdfminorversion\pdfminorversion=7\fi 

\documentclass[11pt]{article}

\PassOptionsToPackage{dvipsnames}{xcolor}
\usepackage{emnlp2023}

\usepackage{times}
\usepackage{latexsym}

\usepackage[T1]{fontenc}

\usepackage[utf8]{inputenc}

\usepackage{inconsolata}

\usepackage{array}
\usepackage{xtab} 
\usepackage{tabularx}
\usepackage{graphicx}
\usepackage{amsmath,amssymb}
\usepackage{stmaryrd}
\usepackage{multirow}
\usepackage{longtable}
\usepackage{tabularray}
\usepackage{booktabs}
\usepackage{colortbl}
\usepackage{caption}
\usepackage{subcaption}
\usepackage{titlesec}
\usepackage{sansmath}
\usepackage{pifont}
\usepackage{enumitem}
\usepackage{arydshln}
\usepackage{xcolor}
\usepackage{tikz}
\usepackage{pgfplots}
\usepackage{pgfplotstable}
\pgfplotsset{compat=1.18}
\usetikzlibrary{patterns,patterns.meta,calc}
\usepgfplotslibrary{groupplots}

\def\ifemptyarg#1{\def\temp{#1}\ifx\temp\empty}

\newif\ifcomments
\commentstrue
\ifcomments
    \providecommand{\jb}[1]{{\protect\color{blue}{[JB: #1]}}}
    \providecommand{\sa}[1]{{\protect\color{red}{[SA: #1]}}}
    \providecommand{\am}[1]{{\protect\color{magenta}{[AM: #1]}}}
    
\else
    \providecommand{\jb}[1]{}
    \providecommand{\sa}[1]{}
    \providecommand{\am}[1]{}
    
\fi

\definecolor{wmHP}{HTML}{3B6FB6}
\pgfplotsset{wmlineHP/.style={color=wmHP, solid, line width=0.9pt, mark=*, mark size=1.6pt, mark options={solid, draw=white, line width=0.3pt}}}
\pgfplotsset{wmbarHP/.style={draw=wmHP!75!black, fill=wmHP!30, postaction={pattern=north east lines, pattern color=wmHP!85!black}}}
\definecolor{wmDP}{HTML}{D0704A}
\pgfplotsset{wmlineDP/.style={color=wmDP, densely dashed, line width=0.9pt, mark=square*, mark size=1.6pt, mark options={solid, draw=white, line width=0.3pt}}}
\pgfplotsset{wmbarDP/.style={draw=wmDP!75!black, fill=wmDP!30, postaction={pattern=crosshatch, pattern color=wmDP!85!black}}}
\definecolor{wmFFN}{HTML}{8E6BB5}
\pgfplotsset{wmlineFFN/.style={color=wmFFN, dashdotted, line width=0.9pt, mark=triangle*, mark size=1.6pt, mark options={solid, draw=white, line width=0.3pt}}}
\pgfplotsset{wmbarFFN/.style={draw=wmFFN!75!black, fill=wmFFN!30, postaction={pattern=dots, pattern color=wmFFN!85!black}}}
\definecolor{wmEN}{HTML}{2E8B6E}
\pgfplotsset{wmlineEN/.style={color=wmEN, densely dotted, line width=0.9pt, mark=diamond*, mark size=1.6pt, mark options={solid, draw=white, line width=0.3pt}}}
\pgfplotsset{wmbarEN/.style={draw=wmEN!75!black, fill=wmEN!30, postaction={pattern=horizontal lines, pattern color=wmEN!85!black}}}
\pgfplotsset{wmerr/.style={error bars/.cd, y dir=both, y explicit, error bar style={solid, line width=0.45pt}, error mark options={rotate=90, mark size=1.3pt, solid, line width=0.45pt}}}
\definecolor{mOA}{HTML}{6BAED6}  
\definecolor{mOB}{HTML}{08519C}  
\definecolor{mQA}{HTML}{FDAE6B}  
\definecolor{mQB}{HTML}{F16913}  
\definecolor{mQC}{HTML}{A63603}  
\definecolor{wmSim}{HTML}{B4462B}
\pgfplotsset{wmsetDepth/.style={color=black!80, solid, line width=0.9pt, mark=*, mark size=1.6pt, mark options={solid, draw=white, line width=0.3pt}}}
\pgfplotsset{wmsetNP/.style={color=wmEN, densely dashed, line width=0.9pt, mark=square*, mark size=1.6pt, mark options={solid, draw=white, line width=0.3pt}}}
\pgfplotsset{wmsetSim/.style={color=wmSim, densely dotted, line width=0.9pt, mark=triangle*, mark size=1.8pt, mark options={solid, draw=white, line width=0.3pt}}}

\title{Architectural Limits on Working Memory Make LLMs More Human-Like}

\begin{document}

\author{Samuel Joseph Amouyal$^{\lambda}$ \hspace{0.5cm} Aya Meltzer-Asscher$^{\dagger,\star}$ \hspace{0.5cm} Jonathan Berant$^{\lambda,\star}$ \\ 
$\lambda$ Blavatnik School of Computer Science, Tel Aviv University, Israel \\
$\dagger$ Department of Linguistics, Tel Aviv University, Israel \\
$\star$ Sagol School of Neuroscience, Tel Aviv University, Israel \\
\texttt{\{samuel.amouyal, joberant\}@cs.tau.ac.il} \\
\texttt{ameltzer@tauex.tau.ac.il}} 

\maketitle
\input{00_abstract}
\input{01_intro}
\input{03_experimental_setup}

\input{04_working_memory_results}

\input{05_sentence_comprehension_results}
\input{06_additional_analyses}
\input{07_conclusion}

\bibliography{custom}
\bibliographystyle{acl_natbib}
\newpage

\appendix

\input{appendix_math_interventions}
\input{appendix_memory_tasks}
\input{appendix_full_results}

\input{appendix_material_construction}
\input{appendix_sentence_examples}
\input{appendix_stats_working_mem}
\input{appendix_stats_comprehension}
\input{appendix_human_analyses}
\input{appendix_prompts}

\end{document}

%% file: 00_abstract.tex
\begin{abstract}
Large language models (LLMs) consistently outperform humans on tasks that strain working memory, a gap commonly attributed to their far larger working memory capacity. To test this hypothesis,  we apply interventions to components of the LLM architecture that target working memory: reducing the hidden dimension to limit storage, and pruning attention heads to limit processing. On classic working memory tasks, both interventions reduce performance significantly, compared to a control intervention. On \emph{sentence comprehension tasks}, attention head pruning selectively impairs comprehension of sentences that strain working memory, relative to sentences that are difficult for reasons unrelated to working memory, and relative to reducing the hidden dimension and our control intervention. 
We collect new human comprehension data and show that head pruning brings model comprehension accuracy closer to humans, but none of our interventions significantly improves the ability to predict human reading times.
\end{abstract}

%% file: 01_intro.tex
\section{Introduction}

The human-like abilities of Large Language Models (LLMs) have sparked a debate about whether LLMs implement a cognitive model similar to humans \cite{mitchell2023debate, mahowald2024dissociating}. One of the points on which humans and LLMs are known to differ is working memory. Working memory is a component of the human cognitive system responsible for holding information in the short term and performing computations on it \cite{working_mem}. Human working memory is limited both in terms of how much information it can hold and how long it can retain said information faithfully \cite{working_mem_limit_1, working_mem_limit_2, working_mem_limit_3}. Moreover, recent studies have shown that LLMs do not seem to suffer from the same working memory limitations as humans \cite{wang2026simulating, oh2026model, amouyal2026comparing}.

\begin{figure*}[t]
    \centering
    \includegraphics[width=\textwidth]{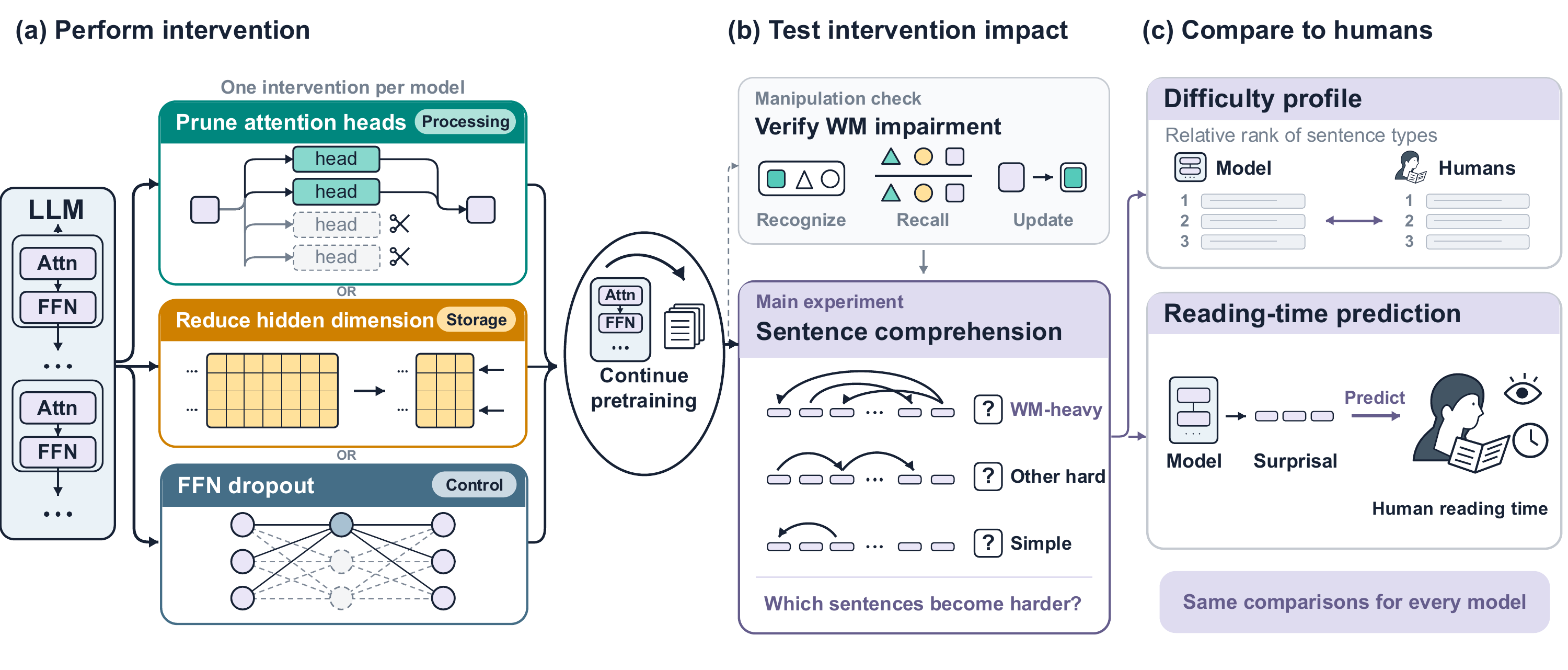}
    \caption{
        Overview of our experimental design. We perform a single intervention on each model and then pretrain the modified model for 6B tokens. We test the impact of our interventions on the working memory using both tasks targeting working memory and sentence comprehension tests. We then verify whether interventions made the models closer to humans than the baseline.
    }
    \label{fig:overview}
\end{figure*}

Some previous studies have tried to reduce the working memory of LLMs. One approach restricts or degrades the context available to a model by truncating context access \cite{kuribayashi-etal-2022-context}, biasing attention toward recent words \cite{de-varda-marelli-2024-locally, clark-etal-2025-linear} or injecting noise into attention activation to mimic inaccurate working memory \cite{xu-etal-2026-memory}. A second approach revisits the ``less is more'' hypothesis by limiting memory during training itself, with a small or gradually expanding context window \cite{edman-bylinina-2023-much, mita-etal-2025-developmentally}. 

All these methods modify LLMs' working memory by changing the \emph{input} to the attention layer, without changing the model implementation of working memory. To the best of our knowledge, the one exception is \citet{timkey-linzen-2023-language} who pretrain a Recurrent Neural Network (RNN) with a single attention head and show it captures human interference better than a model with more attention heads. However, they do not examine state-of-the-art models, and the RNN architecture differs significantly from the more ubiquitous Transformer \cite{vaswani2017attention}, so it is unclear whether their conclusions still hold.

In this paper, we bridge this gap by intervening on the \emph{architecture} of a transformer-based LLM. We perform two working memory (WM)-targeted interventions on LLMs of various sizes and measure their impact on working-memory WM-intensive tasks compared to non-WM-targeted control interventions.

Our interventions target the two components of WM: storage and processing. To constrain storage, we reduce the transformers' hidden dimension, limiting how much information it passes between layers. To constrain processing, we drop attention heads. Attention is the only
mechanism through which the model can retrieve and integrate information stored at other positions, so removing heads limits its ability to operate over the contents of WM. We pair these with a control intervention that perturbs computation without restricting storage or access to it: applying dropout in the feed-forward (FFN) layers, which are commonly viewed as encoding parametric, long-term
knowledge rather than in-context information \cite{geva2021transformer}. After each intervention, we continue pretraining the model for 6B tokens so it can recover from the intervention (as shown in Figure~\ref{fig:overview}).

We first verify that our interventions affect working memory as intended by evaluating the models on the working memory tasks of \citet{wang2026simulating}. These are adaptations of classic working memory tasks, such as recognizing previously seen items, reproducing a given sequence, and tracking variables whose values change over time. Across all models tested, the two working memory interventions reduce performance significantly more than the control intervention. Attention head pruning is the more effective intervention.

We then measure the interventions' effect on \emph{sentence comprehension}. We test three different sentence types: sentences that, according to the psycholinguistic literature, place heavy demands on working memory; sentences that are difficult for humans for reasons unrelated to working memory; and simple baseline sentences. All models answer the baseline sentences perfectly or near-perfectly, confirming they can perform the task. For the two difficult sentence types, we focus on how much more performance drops on WM sentences than on non-WM sentences: the larger this gap, the more selectively the intervention impairs WM. We find that attention head pruning has the most selective effect, impairing comprehension of working memory sentences far more than other sentence types. Reducing hidden dimension also produces an effect more selective than the control intervention in all but one model.

Finally, we analyze whether the WM interventions make models more human-like. First, we collect human comprehension data and test whether the interventions bring model accuracy and ranking of the difficulty of different sentence types closer to humans'. We find that all our interventions bring LLMs closer to humans and that the intervention harming working memory the most is also the one bringing the model the closest to human. Second, we evaluate how well models predict human reading times. LLM surprisal is a strong predictor of reading times across many kinds of sentences, but it fails on sentences that are difficult due to working memory \cite{oh2023does, huang2024large, timkey2025eye, oh2026model}. We therefore test how well the surprisal of the intervened models predicts reading times, both on sentences that strain working memory and on sentences that do not. We find that our interventions do not significantly improve the model's ability to predict reading time compared to the control.

In summary, we show a way to constrain an LLM's architecture to induce human-like working memory limitations. Attention head pruning selectively impairs comprehension of sentences that strain working memory and brings models closest to human behavior. While these interventions do not improve reading time prediction, our results on sentence comprehension establish architectural intervention as a promising tool for modeling human cognitive constraints in LLMs.



%% file: 03_experimental_setup.tex

\section{Experimental Setup}
\label{sec:setup}

Experiments follow a two-step setup. First, we take a pretrained base LM and apply an \emph{intervention}: a structural modification that limits a specific computational resource. Each intervention has a strength parameter, $s$,  controlling the extent of the modification. Second, we perform \emph{continued pretraining} on the SlimPajama dataset \cite{shen2024slimpajamadcunderstandingdatacombinations}, allowing the network to adapt to the modification (which we term \emph{recovery}).


\input{latex_figs/fig_nll_impact}

\subsection{Models}
\label{sec:setup:models}

We study two open-model families with different attention layouts. \textbf{OLMo-2}~\citep{olmo2} uses standard multi-head attention, with one key/value head per query head. We use the 7B and 13B models. We also use \textbf{Qwen3}~\citep{qwen3} at sizes 4B, 8B and 14B parameters. \textbf{Qwen3} uses grouped-query attention (GQA), with either two, four, or five query heads per key-value head.

We always start from the \emph{base} (pretrained-only) checkpoint, rather than instruction-tuned or reasoning variants, since the recovery phase is itself continued pretraining.

\subsection{Interventions}
\label{sec:setup:interventions}

Working memory is the component of the human cognitive system responsible for holding information in the short term, processing it, and making it available to other cognitive processes. To do so, it must store information faithfully, integrate different pieces of information, and retrieve them when needed. Our interventions target these functions separately. To limit the amount of information that can be stored, we reduce the \emph{hidden dimension} of the residual stream. To constrain the ability to retrieve and integrate over that information, we \emph{prune attention heads}. We additionally introduce a control intervention, dropping out \emph{random FFN-neurons}, which does not target a specific role of the working memory.

All interventions follow the same procedure: they are applied uniformly across layers, use the same parameter strength $s$, and are active during recovery training and evaluation. All original model parameters are kept trainable during recovery.


\subsubsection{Attention-head pruning}
\label{sec:setup:heads}

This intervention prunes attention heads from the transformer attention layer. The \emph{strength} parameter $s$ defines the fraction of attention heads we keep, $s \in \{0.9. 0.75, 0.5, 0.25\}$. The original number of attention heads is defined as the number of query heads both in multi-head attention and grouped query attention models. We decide which head to prune following the structured magnitude criterion of LLM-Pruner~\citep{llmpruner}. Each head importance is measured using the Frobenius norm of its weight matrices, and then we the most important attention heads, using the parameter $s$.

\subsubsection{Hidden dimension reduction}
\label{sec:setup:bottleneck}

We reduce the hidden dimension of the residual stream by adding a bottleneck at every internal residual-stream boundary $\ell=1,\ldots,L-1$. 
For a model with hidden dimension $d$, the reduced hidden dimension size is $s \cdot d$, for $s \in \{0.9. 0.75, 0.5, 0.25\}$. The embedding output and final-layer output remain unconstrained. The bottleneck is enforced using a down- and then up- linear projection at every layer boundary. For each layer, we initialize these matrices to minimize the reconstruction loss of the average activation on 10K tokens. This intervention adds $2(L-1)d^2s$ trainable parameters. The full mathematical formulation
and initialization procedure are provided in
Appendix~\ref{app:residual-bottleneck}.

\subsubsection{FFN-neuron dropout (control)}
\label{sec:setup:ffn}

As a control intervention, we randomly remove a fraction of the hidden units in each layer's SwiGLU feed-forward layer.
Specifically, selected units are zeroed before the down projection. The \emph{strength} parameter $s$ defines the fraction of hidden units we keep, $s \in \{0.9. 0.75, 0.5, 0.25\}$.
Masks are sampled independently across layers and
remain fixed throughout recovery and evaluation.
The corresponding mathematical formulation is given in
Appendix~\ref{app:ffn-lesion}.

\subsection{Continued pretraining (recovery)}
\label{sec:setup:recovery}

All models are recovered on the same 6B tokens from SlimPajama~\citep{shen2024slimpajamadcunderstandingdatacombinations} using next-token prediction with cross-entropy loss. For all interventions, we define strength levels $1,2,3,4$ based on the keep ratios of each intervention: $90\%,75\%, 50\%, 25\%$. For full training details, see Appendix~\ref{app:training-details}

\subsection{Evaluating intervention impact}
\label{sec:intervention_impact}

Figure~\ref{fig:nll-rise} reports the resulting NLL increases.
Across the evaluated models, the largest increase is 1.14 nats
(OLMo-2 13B, FFN lesion at $\rho=0.25$), while the average increase is 0.27 nats. The mean increase ranges from 0.23 nats for Qwen3 4B and 8B to 0.36 nats for OLMo-2 13B. Across interventions, FFN dropout and the hidden dimension reduction produce the largest average increases (0.41 and 0.39 nats, respectively), whereas head pruning ledas to the smallest average increase (0.23 nats).

A challenge in comparing different interventions is that we want to compare the effect of an intervention for two interventions that damage the model similarly overall. However, Figure~\ref{fig:nll-rise} shows that different interventions lead to different overall damage. In that scenario, how can we properly compare two interventions?
Our solution is to quantify the impact of the different interventions by measuring the increase in negative log-likelihood (NLL) on WikiText-2 \cite{wikitext-2}  relative to the corresponding base model after recovery.  For each model, intervention and task, we fit a least-squares line through the origin (the base model) relating $\Delta$NLL to the drop in task performance. The slope is the performance lost per nat of language-modelling damage. It lets us compare interventions directly, or estimate the drop at a given $\Delta$NLL.

In subsequent sections, we report changes in performance as a function of increasing NLL to compare results across interventions.

%% file: latex_figs/fig_nll_impact.tex
\begin{figure*}[t]
\centering
\begin{tikzpicture}
\begin{groupplot}[
  group style={group size=5 by 1, horizontal sep=0.55cm, y descriptions at=edge left},
  width=3.75cm, height=3.6cm,
  ymin=-0.05, ymax=1.2, xmin=-0.3, xmax=4.3,
  xtick={0,1,2,3,4}, xticklabels={base,1,2,3,4},
  xlabel={Strength level}, xlabel style={font=\scriptsize, yshift=2pt},
  ylabel={$\Delta$NLL (nats)}, ylabel style={font=\scriptsize},
  tick label style={font=\tiny}, title style={font=\scriptsize, yshift=-4pt},
  axis lines*=left, grid=major, grid style={gray!15},
  legend style={font=\scriptsize, draw=none, legend columns=4,
                /tikz/every even column/.append style={column sep=8pt}},
]
\nextgroupplot[title={OLMo-2 7B}, legend to name=nlllegend]
\addlegendimage{wmlineHP}\addlegendentry{Head pruning}
\addlegendimage{wmlineDP}\addlegendentry{Down-projection}
\addlegendimage{wmlineFFN}\addlegendentry{FFN dropout}
\addplot[wmlineHP, forget plot] coordinates {(0,0.0000) (1,0.0156) (2,0.0580) (3,0.2310) (4,0.5824)};
\addplot[wmlineDP, forget plot] coordinates {(0,0.0000) (1,0.2136) (2,0.2594) (3,0.4127) (4,0.6441)};
\addplot[wmlineFFN, forget plot] coordinates {(0,0.0000) (1,0.1131) (2,0.2668) (3,0.5489) (4,0.9617)};
\addplot[only marks, mark=*, mark size=1.6pt, black, forget plot] coordinates {(0,0)};
\node[anchor=north west, font=\tiny, inner sep=1pt, fill=white] at (rel axis cs:0.03,0.97) {Base NLL: 1.717};
\nextgroupplot[title={OLMo-2 13B}]
\addplot[wmlineHP, forget plot] coordinates {(0,0.0000) (1,0.0073) (2,0.0471) (3,0.1924) (4,0.4972)};
\addplot[wmlineDP, forget plot] coordinates {(0,0.0000) (1,0.2753) (2,0.4455) (3,0.5735) (4,0.7881)};
\addplot[wmlineFFN, forget plot] coordinates {(0,0.0000) (1,0.1521) (2,0.3633) (3,0.7248) (4,1.1432)};
\addplot[only marks, mark=*, mark size=1.6pt, black, forget plot] coordinates {(0,0)};
\node[anchor=north west, font=\tiny, inner sep=1pt, fill=white] at (rel axis cs:0.03,0.97) {Base NLL: 1.515};
\nextgroupplot[title={Qwen3 4B}]
\addplot[wmlineHP, forget plot] coordinates {(0,0.0000) (1,0.0203) (2,0.0721) (3,0.2129) (4,0.6900)};
\addplot[wmlineDP, forget plot] coordinates {(0,0.0000) (1,0.0576) (2,0.1280) (3,0.2811) (4,0.8925)};
\addplot[wmlineFFN, forget plot] coordinates {(0,0.0000) (1,0.0500) (2,0.1495) (3,0.3591) (4,0.6876)};
\addplot[only marks, mark=*, mark size=1.6pt, black, forget plot] coordinates {(0,0)};
\node[anchor=north west, font=\tiny, inner sep=1pt, fill=white] at (rel axis cs:0.03,0.97) {Base NLL: 1.943};
\nextgroupplot[title={Qwen3 8B}]
\addplot[wmlineHP, forget plot] coordinates {(0,0.0000) (1,0.0260) (2,0.0851) (3,0.2824) (4,0.6649)};
\addplot[wmlineDP, forget plot] coordinates {(0,0.0000) (1,0.0673) (2,0.1798) (3,0.4138) (4,0.8138)};
\addplot[wmlineFFN, forget plot] coordinates {(0,0.0000) (1,0.0552) (2,0.1324) (3,0.3036) (4,0.5796)};
\addplot[only marks, mark=*, mark size=1.6pt, black, forget plot] coordinates {(0,0)};
\node[anchor=north west, font=\tiny, inner sep=1pt, fill=white] at (rel axis cs:0.03,0.97) {Base NLL: 1.825};
\nextgroupplot[title={Qwen3 14B}]
\addplot[wmlineHP, forget plot] coordinates {(0,0.0000) (1,0.0178) (2,0.0636) (3,0.2190) (4,0.5535)};
\addplot[wmlineDP, forget plot] coordinates {(0,0.0000) (1,0.0702) (2,0.1739) (3,0.3850) (4,0.7693)};
\addplot[wmlineFFN, forget plot] coordinates {(0,0.0000) (1,0.0683) (2,0.2021) (3,0.4827) (4,0.9172)};
\addplot[only marks, mark=*, mark size=1.6pt, black, forget plot] coordinates {(0,0)};
\node[anchor=north west, font=\tiny, inner sep=1pt, fill=white] at (rel axis cs:0.03,0.97) {Base NLL: 1.735};
\end{groupplot}
\node[anchor=north] at ($(group c3r1.south)+(0,-0.75cm)$) {\pgfplotslegendfromname{nlllegend}};
\end{tikzpicture}
\caption{Language-modeling damage of each intervention: increase in WikiText-2 test NLL (nats per token)
over the base model, after recovery. Levels 1--4 are keep ratios $\rho=0.9, 0.75, 0.5, 0.25$. The black dot is the base model; each panel gives its absolute WikiText-2 test NLL (nats per token).}
\label{fig:nll-rise}
\end{figure*}
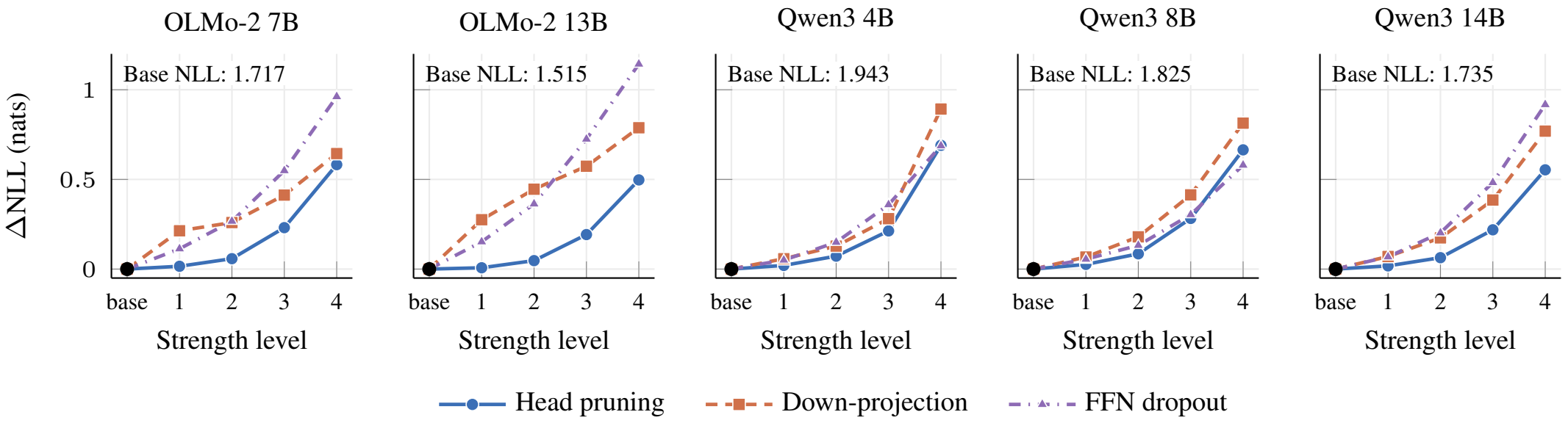

%% file: 04_working_memory_results.tex
\section{Working Memory Tasks}
\label{sec:memory-tasks}

We validate that our interventions specifically target WM by using tasks designed to probe verbal WM directly. We use six tasks, three adapted from \citet{wang2026simulating} and three based on the Sternberg item-recognition paradigm \cite{sternberg1966high}. Together, these tasks assess both the ability to maintain information and the ability to manipulate and update it.

\subsection{Materials}
\paragraph{Item recognition.}
Four tasks assess the ability to retain a memory list over time and recognize whether probes appeared in the list. We use Sternberg-style tasks in which the models are shown lists of words, numbers, or sentences and then asked whether an item was in the list. A fourth task, adapted from \citet{wang2026simulating}, uses a continuous stream of words to examine recognition as the set of previously encountered items grows. These tasks allow us to characterize retention as a function of memory load, serial position, and interference.

\paragraph{Digit span.}
We use forward and backward digit-span tasks to distinguish simple retention from the ability to manipulate maintained information. The model must reproduce a presented digit sequence either in its original order or in reverse. The difference between forward and backward performance measures the additional demands imposed by manipulation.

\input{latex_figs/fig_wm_task_drop_per_nat}

\paragraph{Variable mapping.}
Finally, we use a variable-mapping task adapted from
\citet{wang2026simulating}, in which the model must maintain and update associations between characters and cities as they change over time. We focus on proactive interference, particularly the tendency to retrieve outdated associations after a relocation. Performance therefore measures the ability to update working memory contents rather than simply retain them.

\definecolor{critcolor}{HTML}{B4462B}  
\definecolor{groupbg}{HTML}{F2F2F2}    
\newcommand{\crit}[1]{\textcolor{critcolor}{#1}}
\newcommand{\cond}[1]{\textsf{\small #1}}
\newcommand{\grouprow}[2]{%
  \rowcolor{groupbg}\multicolumn{#1}{@{}l}{\rule{0pt}{2.6ex}\textbf{#2}}\\[0.2ex]}

\begin{table*}[t]
\centering
\scriptsize
\renewcommand{\arraystretch}{1.25}
\begin{tabularx}{\textwidth}{@{}l >{\raggedright\arraybackslash}X >{\raggedright\arraybackslash}X@{}}
\toprule
\textbf{Phenomenon} & \textbf{Control} & \textbf{Hard} \\
\midrule
Embedding depth & The reporter attacked the senator. The reporter resigned. & The reporter \crit{that the senator that the editor praised attacked} resigned. \\
Interference (number of NPs) & The nurse greeted the visitor. & The nurse \crit{beside the teacher near the waitress behind the maid} greeted the visitor. \\
Interference (number of similar features) & The waitress that the \crit{policemen} praised greeted the customer. & The waitress that the \crit{hostess} praised greeted the customer. \\ \midrule
Cataphora        & Before \crit{Maria} finally agreed to meet the journalist who had been calling for weeks, \crit{she} reviewed all of her previous interviews.
                 & Before \crit{she} finally agreed to meet the journalist who had been calling for weeks, \crit{Maria} reviewed all of her previous interviews. \\
It-cleft         & The gardener greeted the mailman. & \crit{It was} the gardener \crit{who} greeted the mailman. \\
Pseudo-cleft     & The chef prepared the salmon. & \crit{What} the chef prepared \crit{was} the salmon. \\
Passive          & The dog bit the man. & The man \crit{was bitten by} the dog. \\
Rare words       & The \crit{scholar} annotated the \crit{old manuscript}. & The \crit{philologist} annotated the \crit{palimpsest}. \\
\bottomrule
\end{tabularx}
\caption{Experimental sets, WM at the top and non-WM at the bottom. For WM sentences, we present only the easiest and hardest levels of strain put on the WM within a set type. For the non-WM sentences, each hard sentence is matched to a control with the
same meaning.}
\label{tab:contrast-sentences}
\end{table*}


\paragraph{Evaluation}
We use the next-token log-probabilities as the LM predictions. Prompts contain a one-sentence instruction and few-shot examples drawn from pools disjoint from the test items.

For binary judgements, we use the log-probability margin between the two possible answers (e.g., \textsc{Yes}/\textsc{No},
\textsc{old}/\textsc{new}, or \textsc{same}/\textsc{different}).
Our primary metric is the AUC of this margin for distinguishing targets from non-targets except for the variable mapping task (4-option accuracy) and digit span (the longest span recalled exactly on at least half the trials).

Further details on task construction, trial counts, scoring, and
evaluation procedures are provided in Appendix~\ref{app:memory-tasks}.

\begin{table*}[t]
\centering\small
\setlength{\tabcolsep}{5pt}
\begin{tabular}{l rr c rr c rr }
\toprule
& \multicolumn{2}{c}{Head pruning} && \multicolumn{2}{c}{Down-projection} && \multicolumn{2}{c}{FFN dropout} \\
  \cmidrule{2-3}\cmidrule{5-6}\cmidrule{8-9}
   & WM & non-WM && WM & non-WM && WM & non-WM  \\
  \midrule
  OLMo-2 7B  & \textbf{25.2} & 11.1 && 23.4 & 22.3 && 16.3 & 12.6 \\
  OLMo-2 13B & 12.3 &  3.3 && 15.7 &  6.0 && \textbf{16.5} &  6.4 \\
  Qwen3 4B   & 15.7 &  6.9 && \textbf{16.7} & 11.9 && 11.3 &  5.2 \\
  Qwen3 8B   & 18.2 & 16.1 && 18.3 & 14.4 && \textbf{19.1} & 16.1 \\
  Qwen3 14B  & 19.2 & 11.1 && 16.8 & 12.3 && \textbf{26.0} & 23.1 \\ \midrule
  Average & 18.1 & 9.7 && 18.2 & 13.4 && 17.8 & 12.7 \\ 
  \bottomrule
  \end{tabular}
  \caption{Accuracy drop (percentage points) from the base model on WM and non-WM sentences, for each model and intervention, averaged over the four values of the strength parameter. Bold: the intervention with the
  largest drop on WM sentences for each model.}
  \label{tab:comp-model-sensitivity}
  \end{table*}

\subsection{Impact of Interventions on Working Memory}
\label{sec:wm-impact}

As mentioned in Section~\ref{sec:intervention_impact}, to compare interventions while accounting for their different effects on general LM competence, we measure task performance and increase in NLL for different values of the strength parameter. We then fit a linear regression model to compute the degradation in WM-related tasks per nat of NLL increase. Figure~\ref{fig:overall-wm-drop} shows the decline in working memory per nat of NLL increase. The results indicate that WM-targeting interventions produce larger impairments than the FFN-dropout control. In particular, attention head pruning appears more damaging than reducing the hidden dimension. The scores of every model and run on each task are listed in Appendix~\ref{app:full-results} (Table~\ref{tab:full-wm}).

Across model-task pairs after normalising for language modelling damage, head pruning produces a larger working memory cost than FFN dropout in 28 of 30 pairs, while the residual-stream bottleneck does so in 26 of 30 pairs. Head pruning also exceeds the bottleneck in 27 of 30 pairs. These orderings are consistent across all five model families and scales considered.

Overall, results suggest that the interventions have
differential effects on WM performance beyond their
effects on general language modeling. The full results, statistical procedure, and detailed comparisons are in
Appendix~\ref{app:wm-statistics}.

%% file: latex_figs/fig_wm_task_drop_per_nat.tex
\begin{figure}[t]
\centering
\begin{tikzpicture}
\begin{axis}[
  ybar, bar width=6pt, width=\linewidth, height=4.6cm, enlarge x limits=0.12,
  symbolic x coords={OLMo-2 7B,OLMo-2 13B,Qwen3 4B,Qwen3 8B,Qwen3 14B}, xtick=data,
  xticklabels={{OLMo-2\\7B},{OLMo-2\\13B},{Qwen3\\4B},{Qwen3\\8B},{Qwen3\\14B}},
  xticklabel style={align=center},
  ymin=0.00, ymax=7.67,
  ylabel={WM drop per nat (task SD)}, ylabel style={font=\scriptsize},
  tick label style={font=\scriptsize}, axis lines*=left, ymajorgrids, grid style={gray!15},
  legend style={font=\scriptsize, draw=none, legend columns=4, at={(0.5,1.02)}, anchor=south,
                /tikz/every even column/.append style={column sep=6pt}},
  legend image code/.code={\draw[#1] (0cm,-0.1cm) rectangle (0.3cm,0.12cm);},
]
\addplot[wmbarHP, wmerr] coordinates {(OLMo-2 7B,2.6120) +- (0,0.2670) (OLMo-2 13B,1.8147) +- (0,0.5272) (Qwen3 4B,5.2376) +- (0,0.3713) (Qwen3 8B,5.8629) +- (0,0.6024) (Qwen3 14B,6.3758) +- (0,0.5983)};
\addlegendentry{Head pruning}
\addplot[wmbarDP, wmerr] coordinates {(OLMo-2 7B,1.5766) +- (0,0.3918) (OLMo-2 13B,1.3005) +- (0,0.2669) (Qwen3 4B,3.2176) +- (0,0.3952) (Qwen3 8B,2.9849) +- (0,0.5257) (Qwen3 14B,2.7996) +- (0,0.7092)};
\addlegendentry{Down-projection}
\addplot[wmbarFFN, wmerr] coordinates {(OLMo-2 7B,1.1661) +- (0,0.2772) (OLMo-2 13B,0.7953) +- (0,0.2206) (Qwen3 4B,1.5242) +- (0,0.4512) (Qwen3 8B,2.1120) +- (0,0.5984) (Qwen3 14B,1.2476) +- (0,0.6173)};
\addlegendentry{FFN dropout}
\end{axis}
\end{tikzpicture}
\caption{Drop in working-memory task performance per nat of NLL increase. Since the tasks use different metrics, each drop is given in units of that task's standard deviation.}
\label{fig:overall-wm-drop}
\end{figure}
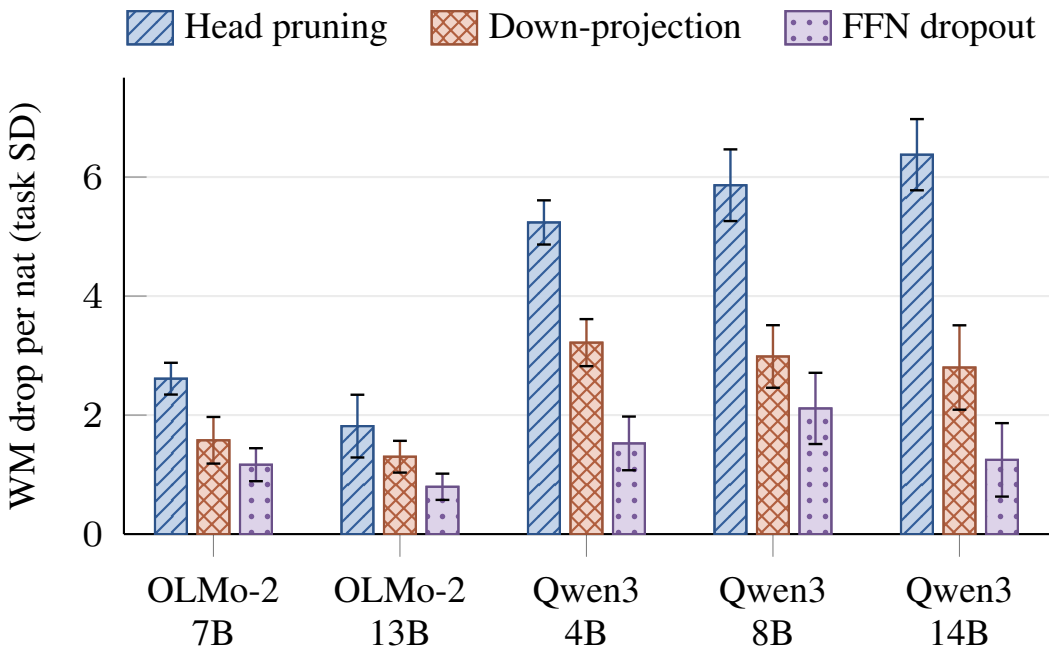

%% file: 05_sentence_comprehension_results.tex
\section{Sentence Comprehension}
\label{sec:comprehension}

Having established that our interventions differentially affect WM performance, we next examine whether these effects extend to sentence comprehension. Namely, we test whether the interventions differentially affect sentences that place heavy demands on working memory.

\subsection{Experimental Material}
\label{sec:comprehension:material}

We evaluate sentence comprehension using yes/no questions over three categories of materials.

\paragraph{Baseline sentences.}
Simple sentences that pose little comprehension difficulty to human readers, such as \emph{``The sky is clear and blue today''}. These provide a measure of whether models can perform the task itself.

\paragraph{Working-memory sentences.}
Our main test targets two sources of WM load: center embedding and similarity-based interference. Center embedding increases the number of simultaneously maintained syntactic dependencies, while interference makes it harder to faithfully encode or retrieve the correct noun phrase in the presence of competing representations. These two dimensions were argued to tax WM in human sentence processing, giving rise to processing difficulty \cite{gibson2000dependency, lewis2006computational, smith2021encoding}. Both manipulations include graded difficulty levels, allowing us to measure how comprehension changes as working-memory demands increase. Examples for the easiest and hardest level of each sentence type are provided in top half of Table~\ref{tab:contrast-sentences}.

\paragraph{Non-WM contrast sentences.}
To distinguish WM-specific impairments from more general degradation of comprehension, we include complex or difficult sentences which arguably do not strain WM, i.e. sentences with non-canonical word order and low lexical frequency. Each is paired with a control sentence expressing the same proposition (examples are provided in bottom half of Table~\ref{tab:contrast-sentences})

An example item of every set, in each of its conditions and with all the questions we ask about it, is given in Appendix~\ref{app:sentence-examples}.

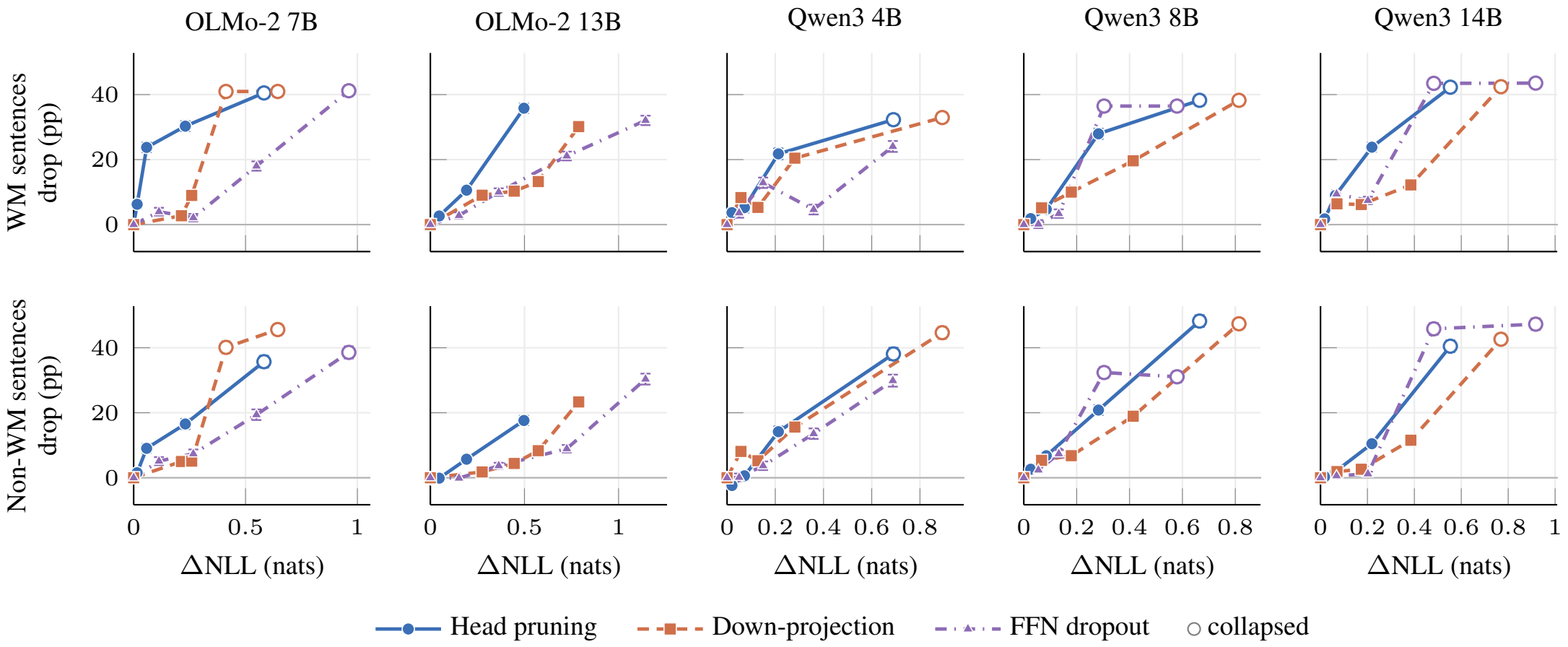
\begin{figure*}[t]
\centering
\begin{tikzpicture}
\begin{groupplot}[
  group style={group size=5 by 2, horizontal sep=0.55cm, vertical sep=0.5cm,
               y descriptions at=edge left, x descriptions at=edge bottom},
  width=3.75cm, height=3.4cm,
  ymin=-8.3, ymax=52.8, xmin=0,
  xlabel={$\Delta$NLL (nats)}, xlabel style={font=\scriptsize, yshift=2pt},
  ylabel style={font=\scriptsize, align=center},
  tick label style={font=\tiny}, title style={font=\scriptsize, yshift=-4pt},
  axis lines*=left, grid=major, grid style={gray!15},
  legend style={font=\scriptsize, draw=none, legend columns=5,
                /tikz/every even column/.append style={column sep=8pt}},
]
\nextgroupplot[title={OLMo-2 7B}, ylabel={WM sentences\\drop (pp)}, legend to name=complegend]
\draw[gray!60] (axis cs:0,0) -- (axis cs:10,0);
\addlegendimage{wmlineHP}\addlegendentry{Head pruning}
\addlegendimage{wmlineDP}\addlegendentry{Down-projection}
\addlegendimage{wmlineFFN}\addlegendentry{FFN dropout}
\addlegendimage{only marks, mark=o, mark size=1.6pt, gray}\addlegendentry{collapsed}
\addplot[wmlineHP, forget plot, wmerr] coordinates {(0.0000,0.00) +- (0,0.00) (0.0156,6.25) +- (0,1.25) (0.0580,23.75) +- (0,1.49) (0.2310,30.29) +- (0,1.54) (0.5824,40.51) +- (0,1.56)};
\addplot[only marks, mark=*, mark size=1.7pt, draw=wmHP, fill=white, line width=0.6pt, forget plot] coordinates {(0.5824,40.51)};
\addplot[wmlineDP, forget plot, wmerr] coordinates {(0.0000,0.00) +- (0,0.00) (0.2136,2.72) +- (0,1.17) (0.2594,8.97) +- (0,1.30) (0.4127,40.96) +- (0,1.56) (0.6441,40.96) +- (0,1.56)};
\addplot[only marks, mark=*, mark size=1.7pt, draw=wmDP, fill=white, line width=0.6pt, forget plot] coordinates {(0.4127,40.96) (0.6441,40.96)};
\addplot[wmlineFFN, forget plot, wmerr] coordinates {(0.0000,0.00) +- (0,0.00) (0.1131,3.97) +- (0,1.20) (0.2668,2.13) +- (0,1.16) (0.5489,18.01) +- (0,1.43) (0.9617,41.18) +- (0,1.56)};
\addplot[only marks, mark=*, mark size=1.7pt, draw=wmFFN, fill=white, line width=0.6pt, forget plot] coordinates {(0.9617,41.18)};
\nextgroupplot[title={OLMo-2 13B}]
\draw[gray!60] (axis cs:0,0) -- (axis cs:10,0);
\addplot[wmlineHP, forget plot, wmerr] coordinates {(0.0000,0.00) +- (0,0.00) (0.0073,0.15) +- (0,0.89) (0.0471,2.65) +- (0,0.97) (0.1924,10.59) +- (0,1.18) (0.4972,35.81) +- (0,1.47)};
\addplot[wmlineDP, forget plot, wmerr] coordinates {(0.0000,0.00) +- (0,0.00) (0.2753,9.04) +- (0,1.14) (0.4455,10.29) +- (0,1.17) (0.5735,13.24) +- (0,1.23) (0.7881,30.15) +- (0,1.44)};
\addplot[wmlineFFN, forget plot, wmerr] coordinates {(0.0000,0.00) +- (0,0.00) (0.1521,2.79) +- (0,0.98) (0.3633,10.00) +- (0,1.16) (0.7248,21.10) +- (0,1.35) (1.1432,32.06) +- (0,1.45)};
\nextgroupplot[title={Qwen3 4B}]
\draw[gray!60] (axis cs:0,0) -- (axis cs:10,0);
\addplot[wmlineHP, forget plot, wmerr] coordinates {(0.0000,0.00) +- (0,0.00) (0.0203,3.68) +- (0,1.50) (0.0721,5.22) +- (0,1.52) (0.2129,21.76) +- (0,1.67) (0.6900,32.28) +- (0,1.69)};
\addplot[only marks, mark=*, mark size=1.7pt, draw=wmHP, fill=white, line width=0.6pt, forget plot] coordinates {(0.6900,32.28)};
\addplot[wmlineDP, forget plot, wmerr] coordinates {(0.0000,0.00) +- (0,0.00) (0.0576,8.31) +- (0,1.56) (0.1280,5.29) +- (0,1.52) (0.2811,20.44) +- (0,1.66) (0.8925,32.94) +- (0,1.69)};
\addplot[only marks, mark=*, mark size=1.7pt, draw=wmDP, fill=white, line width=0.6pt, forget plot] coordinates {(0.8925,32.94)};
\addplot[wmlineFFN, forget plot, wmerr] coordinates {(0.0000,0.00) +- (0,0.00) (0.0500,3.60) +- (0,1.49) (0.1495,12.87) +- (0,1.60) (0.3591,4.63) +- (0,1.51) (0.6876,24.04) +- (0,1.68)};
\nextgroupplot[title={Qwen3 8B}]
\draw[gray!60] (axis cs:0,0) -- (axis cs:10,0);
\addplot[wmlineHP, forget plot, wmerr] coordinates {(0.0000,0.00) +- (0,0.00) (0.0260,1.84) +- (0,1.28) (0.0851,4.71) +- (0,1.33) (0.2824,27.94) +- (0,1.59) (0.6649,38.24) +- (0,1.61)};
\addplot[only marks, mark=*, mark size=1.7pt, draw=wmHP, fill=white, line width=0.6pt, forget plot] coordinates {(0.6649,38.24)};
\addplot[wmlineDP, forget plot, wmerr] coordinates {(0.0000,0.00) +- (0,0.00) (0.0673,5.15) +- (0,1.34) (0.1798,10.00) +- (0,1.42) (0.4138,19.63) +- (0,1.53) (0.8138,38.24) +- (0,1.61)};
\addplot[only marks, mark=*, mark size=1.7pt, draw=wmDP, fill=white, line width=0.6pt, forget plot] coordinates {(0.8138,38.24)};
\addplot[wmlineFFN, forget plot, wmerr] coordinates {(0.0000,0.00) +- (0,0.00) (0.0552,0.15) +- (0,1.24) (0.1324,3.38) +- (0,1.31) (0.3036,36.47) +- (0,1.61) (0.5796,36.47) +- (0,1.61)};
\addplot[only marks, mark=*, mark size=1.7pt, draw=wmFFN, fill=white, line width=0.6pt, forget plot] coordinates {(0.3036,36.47) (0.5796,36.47)};
\nextgroupplot[title={Qwen3 14B}]
\draw[gray!60] (axis cs:0,0) -- (axis cs:10,0);
\addplot[wmlineHP, forget plot, wmerr] coordinates {(0.0000,0.00) +- (0,0.00) (0.0178,1.76) +- (0,1.00) (0.0636,8.97) +- (0,1.19) (0.2190,23.82) +- (0,1.41) (0.5535,42.28) +- (0,1.51)};
\addplot[only marks, mark=*, mark size=1.7pt, draw=wmHP, fill=white, line width=0.6pt, forget plot] coordinates {(0.5535,42.28)};
\addplot[wmlineDP, forget plot, wmerr] coordinates {(0.0000,0.00) +- (0,0.00) (0.0702,6.40) +- (0,1.13) (0.1739,6.18) +- (0,1.12) (0.3850,12.21) +- (0,1.25) (0.7693,42.43) +- (0,1.51)};
\addplot[only marks, mark=*, mark size=1.7pt, draw=wmDP, fill=white, line width=0.6pt, forget plot] coordinates {(0.7693,42.43)};
\addplot[wmlineFFN, forget plot, wmerr] coordinates {(0.0000,0.00) +- (0,0.00) (0.0683,9.41) +- (0,1.19) (0.2021,7.43) +- (0,1.15) (0.4827,43.46) +- (0,1.51) (0.9172,43.53) +- (0,1.51)};
\addplot[only marks, mark=*, mark size=1.7pt, draw=wmFFN, fill=white, line width=0.6pt, forget plot] coordinates {(0.4827,43.46) (0.9172,43.53)};
\nextgroupplot[ylabel={Non-WM sentences\\drop (pp)}]
\draw[gray!60] (axis cs:0,0) -- (axis cs:10,0);
\addplot[wmlineHP, forget plot, wmerr] coordinates {(0.0000,0.00) +- (0,0.00) (0.0156,1.55) +- (0,1.08) (0.0580,9.05) +- (0,1.37) (0.2310,16.55) +- (0,1.57) (0.5824,35.71) +- (0,1.83)};
\addplot[only marks, mark=*, mark size=1.7pt, draw=wmHP, fill=white, line width=0.6pt, forget plot] coordinates {(0.5824,35.71)};
\addplot[wmlineDP, forget plot, wmerr] coordinates {(0.0000,0.00) +- (0,0.00) (0.2136,5.00) +- (0,1.23) (0.2594,5.12) +- (0,1.24) (0.4127,40.12) +- (0,1.86) (0.6441,45.60) +- (0,1.86)};
\addplot[only marks, mark=*, mark size=1.7pt, draw=wmDP, fill=white, line width=0.6pt, forget plot] coordinates {(0.4127,40.12) (0.6441,45.60)};
\addplot[wmlineFFN, forget plot, wmerr] coordinates {(0.0000,0.00) +- (0,0.00) (0.1131,5.12) +- (0,1.24) (0.2668,7.38) +- (0,1.32) (0.5489,19.40) +- (0,1.63) (0.9617,38.57) +- (0,1.85)};
\addplot[only marks, mark=*, mark size=1.7pt, draw=wmFFN, fill=white, line width=0.6pt, forget plot] coordinates {(0.9617,38.57)};
\nextgroupplot[]
\draw[gray!60] (axis cs:0,0) -- (axis cs:10,0);
\addplot[wmlineHP, forget plot, wmerr] coordinates {(0.0000,0.00) +- (0,0.00) (0.0073,-0.36) +- (0,0.64) (0.0471,-0.12) +- (0,0.66) (0.1924,5.71) +- (0,1.03) (0.4972,17.62) +- (0,1.45)};
\addplot[wmlineDP, forget plot, wmerr] coordinates {(0.0000,0.00) +- (0,0.00) (0.2753,1.79) +- (0,0.80) (0.4455,4.40) +- (0,0.96) (0.5735,8.33) +- (0,1.15) (0.7881,23.33) +- (0,1.57)};
\addplot[wmlineFFN, forget plot, wmerr] coordinates {(0.0000,0.00) +- (0,0.00) (0.1521,-0.12) +- (0,0.66) (0.3633,3.69) +- (0,0.92) (0.7248,8.93) +- (0,1.17) (1.1432,30.36) +- (0,1.68)};
\nextgroupplot[]
\draw[gray!60] (axis cs:0,0) -- (axis cs:10,0);
\addplot[wmlineHP, forget plot, wmerr] coordinates {(0.0000,0.00) +- (0,0.00) (0.0203,-2.38) +- (0,1.06) (0.0721,0.60) +- (0,1.20) (0.2129,14.17) +- (0,1.62) (0.6900,38.10) +- (0,1.90)};
\addplot[only marks, mark=*, mark size=1.7pt, draw=wmHP, fill=white, line width=0.6pt, forget plot] coordinates {(0.6900,38.10)};
\addplot[wmlineDP, forget plot, wmerr] coordinates {(0.0000,0.00) +- (0,0.00) (0.0576,8.10) +- (0,1.47) (0.1280,5.24) +- (0,1.38) (0.2811,15.60) +- (0,1.65) (0.8925,44.64) +- (0,1.91)};
\addplot[only marks, mark=*, mark size=1.7pt, draw=wmDP, fill=white, line width=0.6pt, forget plot] coordinates {(0.8925,44.64)};
\addplot[wmlineFFN, forget plot, wmerr] coordinates {(0.0000,0.00) +- (0,0.00) (0.0500,0.12) +- (0,1.18) (0.1495,3.69) +- (0,1.32) (0.3591,13.57) +- (0,1.61) (0.6876,29.88) +- (0,1.85)};
\nextgroupplot[]
\draw[gray!60] (axis cs:0,0) -- (axis cs:10,0);
\addplot[wmlineHP, forget plot, wmerr] coordinates {(0.0000,0.00) +- (0,0.00) (0.0260,2.62) +- (0,0.89) (0.0851,6.79) +- (0,1.10) (0.2824,20.83) +- (0,1.54) (0.6649,48.21) +- (0,1.80)};
\addplot[only marks, mark=*, mark size=1.7pt, draw=wmHP, fill=white, line width=0.6pt, forget plot] coordinates {(0.6649,48.21)};
\addplot[wmlineDP, forget plot, wmerr] coordinates {(0.0000,0.00) +- (0,0.00) (0.0673,5.36) +- (0,1.04) (0.1798,6.79) +- (0,1.10) (0.4138,18.93) +- (0,1.49) (0.8138,47.38) +- (0,1.80)};
\addplot[only marks, mark=*, mark size=1.7pt, draw=wmDP, fill=white, line width=0.6pt, forget plot] coordinates {(0.8138,47.38)};
\addplot[wmlineFFN, forget plot, wmerr] coordinates {(0.0000,0.00) +- (0,0.00) (0.0552,2.38) +- (0,0.87) (0.1324,7.38) +- (0,1.13) (0.3036,32.38) +- (0,1.71) (0.5796,31.07) +- (0,1.70)};
\addplot[only marks, mark=*, mark size=1.7pt, draw=wmFFN, fill=white, line width=0.6pt, forget plot] coordinates {(0.3036,32.38) (0.5796,31.07)};
\nextgroupplot[]
\draw[gray!60] (axis cs:0,0) -- (axis cs:10,0);
\addplot[wmlineHP, forget plot, wmerr] coordinates {(0.0000,0.00) +- (0,0.00) (0.0178,0.36) +- (0,0.61) (0.0636,1.90) +- (0,0.74) (0.2190,10.48) +- (0,1.19) (0.5535,40.48) +- (0,1.75)};
\addplot[only marks, mark=*, mark size=1.7pt, draw=wmHP, fill=white, line width=0.6pt, forget plot] coordinates {(0.5535,40.48)};
\addplot[wmlineDP, forget plot, wmerr] coordinates {(0.0000,0.00) +- (0,0.00) (0.0702,1.90) +- (0,0.74) (0.1739,2.62) +- (0,0.79) (0.3850,11.55) +- (0,1.23) (0.7693,42.62) +- (0,1.76)};
\addplot[only marks, mark=*, mark size=1.7pt, draw=wmDP, fill=white, line width=0.6pt, forget plot] coordinates {(0.7693,42.62)};
\addplot[wmlineFFN, forget plot, wmerr] coordinates {(0.0000,0.00) +- (0,0.00) (0.0683,0.60) +- (0,0.64) (0.2021,1.19) +- (0,0.69) (0.4827,45.83) +- (0,1.77) (0.9172,47.26) +- (0,1.77)};
\addplot[only marks, mark=*, mark size=1.7pt, draw=wmFFN, fill=white, line width=0.6pt, forget plot] coordinates {(0.4827,45.83) (0.9172,47.26)};
\end{groupplot}
\node[anchor=north] at ($(group c3r2.south)+(0,-0.75cm)$) {\pgfplotslegendfromname{complegend}};
\end{tikzpicture}
\caption{Reduction in task performance as a function of increase in NLL. Each point is one intervention level; lines start at the base model (origin). Vertical: drop in accuracy from the base model on WM sentences
(top) and non-WM sentences (bottom).}
\label{fig:comp-drop}
\end{figure*}

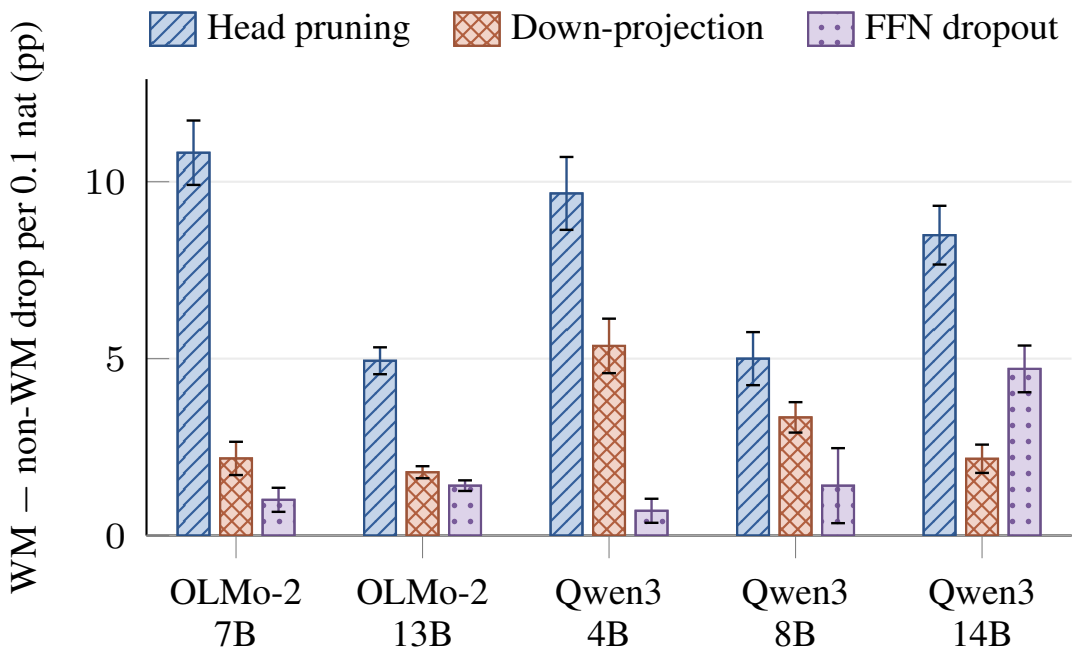
\begin{figure}[t]
\centering
  \begin{tikzpicture}
  \begin{axis}[
    ybar, bar width=6pt, width=\linewidth, height=4.6cm, enlarge x limits=0.12,
    symbolic x coords={OLMo-2 7B,OLMo-2 13B,Qwen3 4B,Qwen3 8B,Qwen3 14B}, xtick=data,
    xticklabels={{OLMo-2\\7B},{OLMo-2\\13B},{Qwen3\\4B},{Qwen3\\8B},{Qwen3\\14B}},
    xticklabel style={align=center},
    ymin=0.0, ymax=12.9,
    ylabel={WM $-$ non-WM drop per 0.1 nat (pp)}, ylabel style={font=\scriptsize},
    tick label style={font=\scriptsize}, axis lines*=left, ymajorgrids, grid style={gray!15},
    legend style={font=\scriptsize, draw=none, legend columns=4, at={(0.5,1.02)}, anchor=south,
                  /tikz/every even column/.append style={column sep=6pt}},
    legend image code/.code={\draw[#1] (0cm,-0.1cm) rectangle (0.3cm,0.12cm);},
    extra y ticks={0}, extra y tick labels={},
    extra y tick style={ymajorgrids=true, major grid style={gray!70, line width=0.4pt}},
  ]
  \addplot[wmbarHP, wmerr] coordinates {(OLMo-2 7B,10.82) +- (0,0.91) (OLMo-2 13B,4.94) +- (0,0.38) (Qwen3 4B,9.67) +- (0,1.03) (Qwen3 8B,5.00) +- (0,0.75) (Qwen3 14B,8.49) +- (0,0.83)};
  \addlegendentry{Head pruning}
  \addplot[wmbarDP, wmerr] coordinates {(OLMo-2 7B,2.18) +- (0,0.47) (OLMo-2 13B,1.79) +- (0,0.17) (Qwen3 4B,5.36) +- (0,0.77) (Qwen3 8B,3.34) +- (0,0.43) (Qwen3 14B,2.17) +- (0,0.40)};
  \addlegendentry{Down-projection}
  \addplot[wmbarFFN, wmerr] coordinates {(OLMo-2 7B,1.01) +- (0,0.34) (OLMo-2 13B,1.41) +- (0,0.15) (Qwen3 4B,0.70) +- (0,0.34) (Qwen3 8B,1.41) +- (0,1.06) (Qwen3 14B,4.71) +- (0,0.66)};
  \addlegendentry{FFN dropout}
  \end{axis}
  \end{tikzpicture}
\caption{Difference in accuracy drop between WM and non-WM sentences,
per 0.1 nat of NLL rise.}
\label{fig:comp-selectivity}
\end{figure}

\subsection{Experimental Setup}
\label{sec:comprehension:setup}

We use few-shot prompting, where each example includes a sentence, a comprehension question, and the correct answer. The in-context examples do not contain any of our structures, to prevent in-context learning. Each model was prompted 8 times, using two system prompts and four example orderings. See Appendix \ref{app:comprehension-setup} for an example of a prompt with each system prompt. 
\subsection{Results}
\label{sec:comprehension:results}

We test two questions. First, \emph{did our interventions affect sentence comprehension at all?} Second, and more importantly, \emph{did they affect the comprehension of sentences that strain WM differently from other sentences?}

We define \emph{WM sentences} as all conditions beyond the easiest condition in each of the three WM configurations, and \emph{non-WM sentences} as the difficult member of each of the five non-WM configurations. The accuracy of every model and run on each set is listed in Appendix~\ref{app:full-results} (Table~\ref{tab:full-comp}).

\input{latex_figs/fig_human_summary}

\subsubsection{Intervention damage}
\label{sec:comprehension:intervention}

First, both the base models and the intervened models achieve accuracy well over 95\% on baseline sentences, meaning they succeed in the task.

\paragraph{Average drop per intervention.}
Head pruning, down-projection and FFN dropout lead to similar decreases in accuracy on WM sentences (17.8--18.2 points; Table~\ref{tab:comp-model-sensitivity}), but not on non-WM sentences (head pruning costs 9.7 points, against 12.7 for FFN dropout and 13.4 for down-projection). 

\paragraph{Sensitivity of each model.} The models differ in which intervention hurts them most (Table~\ref{tab:comp-model-sensitivity}), but in all five, head pruning reduces accuracy more on WM sentences than on non-WM sentences (by 2.1--14.1 points).

\paragraph{Effect of strength.}
At strength levels $1, 2$, the drops are small on WM sentences (4.3 and 8.1 points averaged across models) and nonexistent on non-WM sentences (0.0 in both cases). At strength level $3$, the drops rise sharply (23.0 and 13.0 points), and at level $4$ the models lose 36.7 accuracy points on WM and 34.6 on non-WM sentences. At this level, the models fail in the task. The interventions are ``too strong'', and some models collapse, giving nearly constant answers or performing at chance, thus causing the differences between sentence types to disappear. We exclude the collapsed runs from the subsequent regression analyses.

\subsubsection{Damage selectivity}
\label{sec:comprehension:selective}

Having established that our interventions harm sentence comprehension, we ask how selective this damage is. If our interventions selectively harm working memory, then the difference in accuracy drop between WM and non-WM sentences should be larger for our WM-interventions than for our control intervention. We test this using the methodology presented in Section~\ref{sec:intervention_impact}.

Figure~\ref{fig:comp-selectivity} shows that \emph{for all models} head pruning produces the most WM-selective damage. Per 0.1 nat of NLL drop, accuracy on WM sentences drops 4.9--10.8 points more than on non-WM, compared to 1.8--5.4 for the hidden dimension reduction and 0.7--4.7 for FFN dropout.

\paragraph{Statistical test.}
For each model and intervention, we define two quantities. The \emph{WM cost} is the drop in accuracy on WM sentences per nat of NLL rise (the slope of the fit). The \emph{selectivity} is the WM cost minus the same slope on non-WM sentences, i.e.\ how much more the WM sentences lose than the non-WM sentences for the same damage. The first one looks only at the drop on WM sentences whereas the second looks measures how much of the drop is specific to WM sentences. We test whether intervention $A$ has a larger WM cost and whether it has a stronger selectivity than intervention $B$ with a one-sided exact sign test. We find that head pruning has both a significantly larger WM cost and greater selectivity than the FFN dropout control. WM cost is not higher in hidden-dimension reduction compared to FFN dropout, and selectivity is slightly higher but not significantly. See Appendix~\ref{app:comp-statistics} for full test details.

  
Overall, the sentence comprehension results offer a crucial new insight. While both attention head pruning and hidden dimension reduction has an effect larger than the control on tasks targeting verbal WM outside of language processing, only attention head pruning has a selective effect on sentence comprehension.

%% file: latex_figs/fig_human_summary.tex
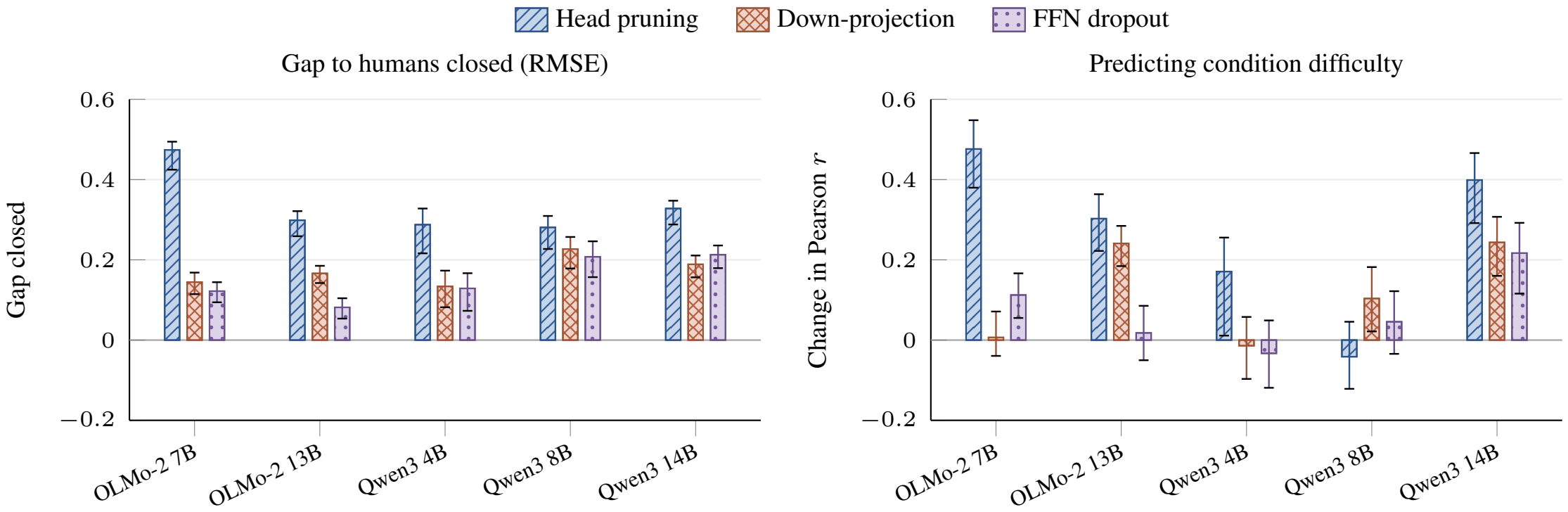
\begin{figure*}[t]
\centering
\begin{tikzpicture}
\begin{groupplot}[group style={group size=2 by 1, horizontal sep=1.6cm},
  ybar, /pgf/bar width=4pt, width=0.47\linewidth, height=4.6cm, enlarge x limits=0.13, ymin=-0.2, ymax=0.6,
  symbolic x coords={OLMo-2 7B,OLMo-2 13B,Qwen3 4B,Qwen3 8B,Qwen3 14B}, xtick=data,
  tick label style={font=\tiny}, xticklabel style={font=\tiny, rotate=25, anchor=north east, inner sep=1pt}, ylabel style={font=\scriptsize},
  title style={font=\scriptsize, yshift=-4pt}, axis lines*=left, ymajorgrids, grid style={gray!15},
  extra y ticks={0}, extra y tick labels={}, extra y tick style={ymajorgrids=true, major grid style={gray!70, line width=0.4pt}},
  legend style={font=\scriptsize, draw=none, legend columns=3, /tikz/every even column/.append style={column sep=8pt}},
  legend image code/.code={\draw[#1] (0cm,-0.1cm) rectangle (0.3cm,0.12cm);}]
\nextgroupplot[title={Gap to humans closed (RMSE)}, ylabel={Gap closed}, legend to name=hslegend]
\addplot[wmbarHP, wmerr] coordinates {(OLMo-2 7B,0.4740) += (0,0.0205) -= (0,0.0493) (OLMo-2 13B,0.2987) += (0,0.0227) -= (0,0.0398) (Qwen3 4B,0.2877) += (0,0.0402) -= (0,0.0714) (Qwen3 8B,0.2809) += (0,0.0285) -= (0,0.0538) (Qwen3 14B,0.3280) += (0,0.0194) -= (0,0.0398)};
\addlegendentry{Head pruning}
\addplot[wmbarDP, wmerr] coordinates {(OLMo-2 7B,0.1445) += (0,0.0237) -= (0,0.0300) (OLMo-2 13B,0.1663) += (0,0.0188) -= (0,0.0241) (Qwen3 4B,0.1340) += (0,0.0391) -= (0,0.0522) (Qwen3 8B,0.2269) += (0,0.0301) -= (0,0.0485) (Qwen3 14B,0.1888) += (0,0.0220) -= (0,0.0324)};
\addlegendentry{Down-projection}
\addplot[wmbarFFN, wmerr] coordinates {(OLMo-2 7B,0.1220) += (0,0.0223) -= (0,0.0278) (OLMo-2 13B,0.0816) += (0,0.0227) -= (0,0.0280) (Qwen3 4B,0.1289) += (0,0.0378) -= (0,0.0560) (Qwen3 8B,0.2076) += (0,0.0386) -= (0,0.0507) (Qwen3 14B,0.2128) += (0,0.0230) -= (0,0.0335)};
\addlegendentry{FFN dropout}
\nextgroupplot[title={Predicting condition difficulty}, ylabel={Change in Pearson $r$}]
\addplot[wmbarHP, wmerr] coordinates {(OLMo-2 7B,0.4762) += (0,0.0718) -= (0,0.0964) (OLMo-2 13B,0.3027) += (0,0.0609) -= (0,0.0805) (Qwen3 4B,0.1708) += (0,0.0847) -= (0,0.1596) (Qwen3 8B,-0.0414) += (0,0.0871) -= (0,0.0801) (Qwen3 14B,0.3989) += (0,0.0673) -= (0,0.1073)};
\addplot[wmbarDP, wmerr] coordinates {(OLMo-2 7B,0.0066) += (0,0.0646) -= (0,0.0460) (OLMo-2 13B,0.2410) += (0,0.0436) -= (0,0.0566) (Qwen3 4B,-0.0140) += (0,0.0717) -= (0,0.0828) (Qwen3 8B,0.1037) += (0,0.0783) -= (0,0.0821) (Qwen3 14B,0.2435) += (0,0.0637) -= (0,0.0834)};
\addplot[wmbarFFN, wmerr] coordinates {(OLMo-2 7B,0.1124) += (0,0.0540) -= (0,0.0573) (OLMo-2 13B,0.0179) += (0,0.0675) -= (0,0.0681) (Qwen3 4B,-0.0330) += (0,0.0820) -= (0,0.0859) (Qwen3 8B,0.0457) += (0,0.0762) -= (0,0.0800) (Qwen3 14B,0.2168) += (0,0.0754) -= (0,0.1010)};
\end{groupplot}
\node[anchor=south] at ($(group c1r1.north)!0.5!(group c2r1.north)+(0,0.35cm)$) {\pgfplotslegendfromname{hslegend}};
\end{tikzpicture}
\caption{Effect of each intervention on the similarity to human comprehension. Left: share of the distance between the base model and humans that is closed. Right: change in the Pearson correlation between the model's and the humans' condition accuracies.} 
\label{fig:human-summary}
\end{figure*}

%% file: 06_additional_analyses.tex
\section{Similarity to humans analysis}
\label{sec:analysis}

The previous sections showed that head pruning, and to a lesser extent down-projection, disproportionately damage WM and the comprehension of WM-straining sentences. We now ask whether this damage also makes models more \emph{human-like}. We verify our intervened models' ability to predict human comprehension accuracy (Section~\ref{sec:analysis:comprehension}) and human reading times (Section~\ref{sec:analysis:rt}).

\subsection{Similarity to human comprehension}
\label{sec:analysis:comprehension}

We apply the same procedure to humans as we did to LLMs and measure their accuracy on comprehension questions about our experimental sentences. For each phenomenon,\footnote{Except passive, which we did not add because strong semantic bias allows answering both questions} we collect comprehension results for a single question type. For a full overview of the human experimental setup and results, see Appendix~\ref{app:human-data}.

\input{latex_figs/fig_rt_levels}

The base model is far more accurate than humans on both WM and non-WM sentences (81--93\% vs.\ 61\% on the 13 WM conditions, 95--98\% vs.\ 81\% on the 8 non-WM conditions; Table~\ref{tab:human-conditions}). One possible contributor to this pattern is WM: even sentences not designed to tax WM require holding and integrating material in memory. Moreover, humans are 20 points less accurate on WM than on non-WM sentences, whereas the base models lose only 4--14 points.

If WM differences explain part of this basic result, limiting the model's WM should make it more human-like in two ways: (1) the WM interventions should close more of the accuracy gap between humans and LLMs than the control intervention, and (2) the WM interventions should reduce accuracy more on WM than on non-WM sentences, recovering the human relative difficulty pattern.




\paragraph{Accuracy gap}

We measure the reduction in the accuracy gap to humans between a base model and an intervened model with $\mathrm{gap\ closed}(m, b) = 1 - \frac{\mathrm{RMSE}_m}{\mathrm{RMSE}_b},$ where $RMSE_m$ is the Root Mean Squared Error (RMSE) of the intervened model $m$ compared to humans, and $RMSE_b$ is the RMSE of the base model $b$ compared to humans. First, from Figure~\ref{fig:human-summary}, we see that with per-nat normalization (across different values of the strength parameter), attention pruning brings the models closest to humans. Additionally, without normalisation, when looking at each strength level independently, the intervention and strength setup that brings models closest to humans is also attention pruning. For a full breakdown, see Appendix~\ref{app:human-gap}.

\paragraph{Condition difficulty prediction}

We measure how well a model predicts the relative difficulty of each condition by calculating the Pearson correlation between the average accuracy of the 21 conditions for humans and models. From Figure~\ref{fig:human-summary}, we see that with per-nat normalization, attention pruning makes models closest to humans for all models but Qwen3-8b (where hidden dimension reduction performs best). Additionally, across all 12 configurations (3 interventions $\times$ 4
strengths), the single configuration that brings each model closest to humans always uses attention head pruning. For the full details and results, see Appendix~\ref{app:human-difficulty}.

Overall, models after attention head pruning better predict the accuracy and relative difficulty of different sentence types in human sentence comprehension. This suggests that the gap in WM capacity is a key driver of the difference between humans and LLMs in processing outcomes (i.e., sentence comprehension).

\subsection{Predicting human reading times}
\label{sec:analysis:rt}

While surprisal from language models was shown to robustly correlate with human reading times, it underpredicts the slowdowns caused by specific, challenging syntactic constructions \citep{van2021single, huang2024large}. If our interventions bring a model's memory closer to humans', its surprisal might capture more of the slowdowns attributed to WM. For the full methodology of how we predict reading time from surprisal see Appendix~\ref{app:rt}.

\paragraph{Material and metric.}
We use reading time measurements on 120 experimental sets with a reliable human effect, from 15 self-paced reading, eye-tracking and Maze datasets \citep[][see Table~\ref{tab:rt-datasets}]{bartek2011search, boyce2020maze, frank2016cross, hahn2022resource, huang2024large, laurinavichyute2024agreement, mertzen2023syntactic, paape2022estimating, prasad2021rapid, smith2021encoding, swets2008underspecification, vani2021using, vasishth2010short, vasishth2018statistical, wilcox2021targeted}. The studies test three types of WM sentences (centre embedding, interference and long-dependency) and two types of non-WM sentences (garden path and grammaticality violations). For each model, we compute the surprisal difference between each experimental sentence and its matched baseline, convert that difference into a predicted reading-time slowdown, and report this prediction as a \emph{percentage of the slowdown observed in humans}. 

\paragraph{Results.}
The base models predict 12--16\% of the slowdown on the non-WM sentences, but only about $-2$ to $+2\%$ on the WM sentences. This is in line with previous results from \citet{huang2024large}.
The interventions barely change the percentage of human slowdown predicted (Figure~\ref{fig:rt-levels}). On the WM sentences, the base models predict between $-2\%$ and $2\%$ of the human slowdown, while the intervened models raise this share by between $-0.4\%$ and $2.0\%$. On the non-WM sentences, the percentage of slowdown predicted falls by 2 to 3 points at the strongest level with all three interventions.
The one change that is specific to the WM interventions is on the embedding-depth contrasts of \citet{hahn2022resource}. There, per nat of NLL the percentage of human slowdown predicted rises by 7.8 points with head pruning and 5.1 with down-projection, in all five models, against 0.5 with FFN dropout. However, the effect is small and uneven: head pruning moves the share from $-3.7\%$ to about $0\%$ at the strongest level, with a gain of 12.5 points in Qwen3 4B and 0.9 to 3.1 in the other models. The other center-embedding contrasts do not move.

To summarize, unlike sentence comprehension, head pruning does not make models more similar to humans in terms of explaining reading times. 

%% file: latex_figs/fig_rt_levels.tex
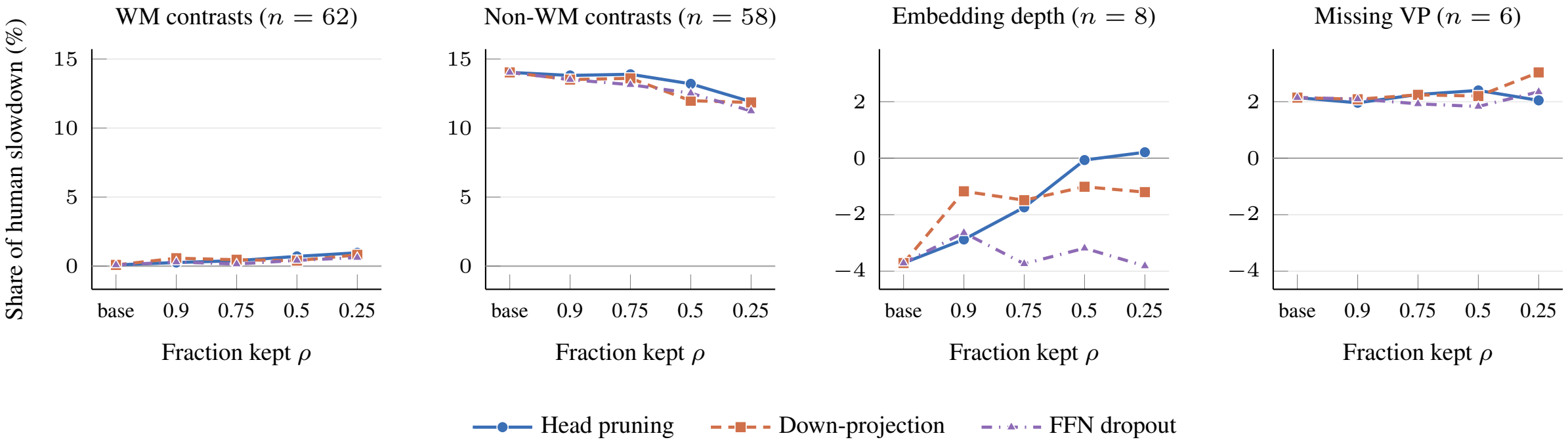
\begin{figure*}[t]
\centering
\begin{tikzpicture}
\begin{groupplot}[
  group style={group size=4 by 1, horizontal sep=1.05cm},
  width=4.5cm, height=4.0cm,
  symbolic x coords={base,0.9,0.75,0.5,0.25}, xtick=data, enlarge x limits=0.1,
  tick label style={font=\tiny}, xlabel style={font=\scriptsize}, ylabel style={font=\scriptsize}, title style={font=\scriptsize, yshift=-4pt},
  axis lines*=left, ymajorgrids, grid style={gray!15}, xlabel={Fraction kept $\rho$},
  extra y ticks={0}, extra y tick labels={}, extra y tick style={ymajorgrids=true, major grid style={gray!70, line width=0.4pt}},
  legend style={font=\scriptsize, draw=none, legend columns=3, /tikz/every even column/.append style={column sep=8pt}},
]
\nextgroupplot[title={WM contrasts ($n=62$)}, ymin=-1.68, ymax=15.72, ylabel={Share of human slowdown (\%)}, legend to name=rtlevlegend]
\addplot[wmlineHP] coordinates {(base,0.086) (0.9,0.260) (0.75,0.394) (0.5,0.705) (0.25,0.965)};
\addlegendentry{Head pruning}
\addplot[wmlineDP] coordinates {(base,0.086) (0.9,0.572) (0.75,0.461) (0.5,0.399) (0.25,0.816)};
\addlegendentry{Down-projection}
\addplot[wmlineFFN] coordinates {(base,0.086) (0.9,0.295) (0.75,0.151) (0.5,0.415) (0.25,0.622)};
\addlegendentry{FFN dropout}
\nextgroupplot[title={Non-WM contrasts ($n=58$)}, ymin=-1.68, ymax=15.72]
\addplot[wmlineHP] coordinates {(base,14.034) (0.9,13.813) (0.75,13.897) (0.5,13.205) (0.25,11.908)};
\addplot[wmlineDP] coordinates {(base,14.034) (0.9,13.513) (0.75,13.604) (0.5,11.982) (0.25,11.856)};
\addplot[wmlineFFN] coordinates {(base,14.034) (0.9,13.512) (0.75,13.144) (0.5,12.529) (0.25,11.236)};
\nextgroupplot[title={Embedding depth ($n=8$)}, ymin=-4.64, ymax=3.86]
\addplot[wmlineHP] coordinates {(base,-3.711) (0.9,-2.877) (0.75,-1.739) (0.5,-0.066) (0.25,0.210)};
\addplot[wmlineDP] coordinates {(base,-3.711) (0.9,-1.172) (0.75,-1.487) (0.5,-1.011) (0.25,-1.201)};
\addplot[wmlineFFN] coordinates {(base,-3.711) (0.9,-2.639) (0.75,-3.737) (0.5,-3.187) (0.25,-3.814)};
\nextgroupplot[title={Missing VP ($n=6$)}, ymin=-4.64, ymax=3.86]
\addplot[wmlineHP] coordinates {(base,2.144) (0.9,1.960) (0.75,2.253) (0.5,2.398) (0.25,2.046)};
\addplot[wmlineDP] coordinates {(base,2.144) (0.9,2.085) (0.75,2.242) (0.5,2.200) (0.25,3.036)};
\addplot[wmlineFFN] coordinates {(base,2.144) (0.9,2.096) (0.75,1.923) (0.5,1.830) (0.25,2.349)};
\end{groupplot}
\node[anchor=north] at ($ (group c2r1.south east)!0.5!(group c3r1.south west)+(0,-1.0cm)$) {\pgfplotslegendfromname{rtlevlegend}};
\end{tikzpicture}
\caption{Share of the human slowdown predicted by surprisal at each intervention strength, averaged over the five models. The two left panels show all WM contrasts against all NWM contrasts. The two right panel split the center-embedding contrasts into the embedding-depth contrasts of \citet{hahn2022resource} and the missing-verb-phrase contrasts of \citet{vasishth2010short} and \citet{frank2016cross}. $n$: number of contrasts.}
\label{fig:rt-levels}
\end{figure*}

%% file: 07_conclusion.tex
\section{Conclusion}

In this paper, we aim to modify the architectures of LLMs to  reduce their working memory. We propose two interventions, each targeting a different component of working memory: reducing the hidden dimension to constrain storage, and pruning attention heads to constrain the ability to retrieve and integrate stored information. We compare these interventions against a control intervention, i.e., dropping out random FFN neurons.

Both WM interventions reduced performance on tasks targeting WM more than the control did, with attention head pruning showing a larger effect. The same pattern held for sentence comprehension: Head pruning impaired comprehension of sentences that strain WM far more than comprehension of sentences that are difficult for other reasons. Head pruning also made models closest to human comprehension, in both accuracy and the ranking of difficulty across sentence types. However, none of the interventions improved how well model surprisal predicts human reading times.

Our results suggest that architectural interventions are a promising way to model human cognitive constraints in LLMs. Unlike methods that restrict the model's input, they change how the model stores and processes information. Future work could combine the two interventions, apply them during pretraining from scratch rather than continued pretraining, and examine why comprehension gains do not carry over to reading time prediction.

%% file: appendix_math_interventions.tex
\section{Mathematical Details of the Interventions}
\label{app:interventions}

This appendix provides the mathematical formulations and
implementation details of the interventions introduced in
Section~\ref{sec:setup:interventions}.

\subsection{Attention-head pruning}
\label{app:head-pruning}

We prune entire key-value (KV) groups, where a group consists of
one KV head and its associated query heads. This corresponds to
multiple query heads per KV group in Qwen3's grouped-query
attention (GQA), and a single query head per group in OLMo-2's
standard multi-head attention.

For each KV group $j$ in layer $\ell$, we compute an importance
score following the structured magnitude criterion of
LLM-Pruner~\citep{llmpruner}. The score is the sum of the
Frobenius norms of the corresponding attention-projection slices:
\begin{equation}
\begin{aligned}
s_j^{(\ell)} ={}&
\|W_Q^{(\ell)}[\mathcal{Q}_j,:]\|_F
+\|W_K^{(\ell)}[\mathcal{K}_j,:]\|_F\\
&+\|W_V^{(\ell)}[\mathcal{K}_j,:]\|_F
+\|W_O^{(\ell)}[:,\mathcal{Q}_j]\|_F.
\end{aligned}
\label{eq:head-score}
\end{equation}
Here, $\mathcal{Q}_j$ and $\mathcal{K}_j$ index the query and
key-value projection rows associated with group $j$, respectively.
Their sizes are $g d_{\text{head}}$ and $d_{\text{head}}$,
where $g$ denotes the number of query heads per KV group and
$d_{\text{head}}$ is the head dimension.

Given a keep ratio $\rho$, we retain the top
\begin{equation}
k=\max(1,\operatorname{round}(\rho n_{kv}))
\end{equation}
KV groups in each layer, where $n_{kv}$ is the original number
of KV groups. Selection is performed independently across layers.

For QK-norm weights, we slice the weights when they are
projection-wide, as in OLMo-2, and leave them unchanged when
they are shared across heads, as in Qwen3.

\subsection{Residual-stream rank bottleneck}
\label{app:residual-bottleneck}

Unlike head pruning, which removes attention slots, the
residual-stream bottleneck restricts information flow between
successive layers. At every internal boundary
$\ell=1,\ldots,L-1$, we apply a rank-$r$ linear map:
\begin{equation}
\mathbf{h}^{(\ell)}_t
\leftarrow
U^{(\ell)}D^{(\ell)}\mathbf{h}^{(\ell)}_t,
\end{equation}
where
\begin{equation}
D^{(\ell)}\in\mathbb{R}^{r\times d},
\qquad
U^{(\ell)}\in\mathbb{R}^{d\times r}.
\label{eq:bottleneck}
\end{equation}

The embedding output and final-layer output remain unconstrained.
All original model weights are otherwise unchanged; only the
inter-layer representations are bottlenecked. Since the map is
factorized into two matrices, its rank is at most $r$.

\paragraph{PCA initialization.}
We initialize each bottleneck using principal component analysis
(PCA) on activations collected from the corresponding layer
boundary. Specifically, for each boundary $\ell$, we pass 256
WikiText-2 training chunks, containing up to 512 tokens each,
through the model and compute the activation second-moment matrix
\begin{equation}
C^{(\ell)}
=
\mathbb{E}_t
\left[
\mathbf{h}^{(\ell)}_t
\mathbf{h}^{(\ell)\top}_t
\right].
\end{equation}

Let $V_r^{(\ell)}\in\mathbb{R}^{d\times r}$ contain the
eigenvectors corresponding to the $r$ largest eigenvalues of
$C^{(\ell)}$. We initialize the bottleneck factors as
\begin{equation}
D^{(\ell)}=V_r^{(\ell)\top},
\qquad
U^{(\ell)}=V_r^{(\ell)}.
\end{equation}
Consequently, the initial bottleneck map is
\begin{equation}
U^{(\ell)}D^{(\ell)}
=
V_r^{(\ell)}V_r^{(\ell)\top},
\end{equation}
which projects activations onto the subspace spanned by the
top-$r$ eigenvectors.

We do not subtract the activation mean before computing the
second-moment matrix, since the mean is part of the signal
we aim to preserve.

During recovery, $U^{(\ell)}$ and $D^{(\ell)}$ are jointly
trained with the remaining model parameters. Their dimensions
remain fixed, allowing the bottleneck to adapt while retaining
rank at most $r$. Across all internal boundaries, the
intervention introduces
\begin{equation}
2(L-1)dr
\end{equation}
additional trainable parameters.

\subsection{FFN-neuron lesion}
\label{app:ffn-lesion}

In each layer, we randomly select a subset of SwiGLU hidden units and zero their activations before the down projection. The resulting feed-forward transformation is
\begin{equation}
\begin{aligned}
\operatorname{FFN}^{(\ell)}(\mathbf{x})
={}&W_{\text{down}}^{(\ell)}
\Bigl(
\mathbf{m}^{(\ell)}
\odot
\bigl[
\operatorname{SiLU}
(W_{\text{gate}}^{(\ell)}\mathbf{x})
\\
&\qquad\odot
W_{\text{up}}^{(\ell)}\mathbf{x}
\bigr]
\Bigr),
\end{aligned}
\label{eq:ffn-mask}
\end{equation}
where $\odot$ denotes element-wise multiplication and the mask entries are sampled independently according to
\begin{equation}
m_i^{(\ell)}
\overset{\text{i.i.d.}}{\sim}
\operatorname{Bernoulli}(1-p).
\end{equation}

Thus, each hidden unit is retained with probability $1-p$ and removed with probability $p$.

Masks are sampled independently for each layer using seed 42 and are kept fixed throughout recovery and evaluation, unlike conventional dropout. Surviving units are not rescaled, so the capacity removed by the lesion is not compensated for. 
Masked units receive no task gradients. Consequently, the intervention is equivalent to structured FFN-neuron pruning during recovery, except that units are selected randomly rather than according to an importance criterion.

\subsection{Training details}
\label{app:training-details}

We use AdamW with $(\beta_1,\beta_2)=(0.9,0.95)$, weight decay
$0.1$, gradient clipping at $1.0$, and a peak learning rate of
$3\times10^{-5}$. Learning rate scheduling consists of 150 warm-up steps followed by cosine decay to 10\% of the peak.

The standard global batch size is $2^{21}$ tokens per step,
corresponding to 2,862 steps per 6B-token run.

%% file: appendix_memory_tasks.tex
\section{Working Memory Task Details}
\label{app:memory-tasks}

This appendix describes the construction and evaluation procedures
for the six working-memory tasks introduced in
Section~\ref{sec:memory-tasks}.

\subsection{Item Recognition Tasks}

\paragraph{Word probe.}
The word-probe task is a classic Sternberg item-recognition task.
Models study lists of $L\in\{2,4,\dots,64\}$ words, with 100 trials
per list size. Half of the test probes correspond to studied words,
balanced across serial positions, while the other half are unstudied.
This allows us to measure performance as a function of set size
and serial position.

\paragraph{Number probe.}
The number-probe task uses numbers between 0 and 999, with 120
trials per set size. Negative probes are divided into three
categories: new numbers, transposed numbers (e.g.,
$47\!\to\!74$), and neighbouring numbers ($\pm1$).
False alarms to transposed numbers can reveal reliance on a
bag-of-digits representation, whereas false alarms to neighbouring
numbers can reveal approximate magnitude-based representations.

\paragraph{Sentence probe.}
The sentence-probe task uses 646 minimal paris of sentences from psycholinguistic studies, yielding 1,292 trials. Each test sentence is paired
with a topically matched lure. The materials include sentences with cataphora, subject- and object-relative clauses,
and agreement attraction. These contrasts test whether increased
syntactic processing demands impair retention.

\paragraph{Word recognition.}
Adapted from \citet{wang2026simulating}, this task presents a
continuous stream of words. We use 20 streams of 200 words each,
with each word having a probability of 0.5 of having appeared
previously. Consequently, the number of previously encountered
words grows to approximately 100. We track hit rates as a function
of lag, and false-alarm rates as a function of set size. The
headline score is the number of correct responses before the
third error.

\subsection{Digit Span}

The digit-span task is our only production-based task. The model
must reproduce sequences of 2--20 digits, with 20 trials per
sequence length, either in the original order (forward) or in
reverse order.

We consider a sequence correct if every gold token is the
argmax token given the gold prefix, corresponding to exact
greedy recall. We report both the longest sequence length
recalled correctly on at least 50\% of trials and the original
adaptive span measure. The forward--reverse performance gap
provides an estimate of the additional cost of manipulating
maintained information.

\subsection{Variable Mapping}

Adapted from \citet{wang2026simulating}, this task assesses the
ability to maintain and update changing associations.

In each of 50 runs, 10 characters are initially assigned cities,
followed by 10 randomly generated relocations. After every
second statement, the model is asked to identify a character's
current city. Candidate answers consist either of the original
four options or of all cities appearing in the context. We score
candidates using their summed log-probabilities.

Our primary diagnostic is the \emph{stale-error rate}: the
fraction of moved characters incorrectly assigned to a former city.
This measures proactive interference from outdated associations.
The headline score is the number of bindings maintained at the last correct response before the first error.

%% file: appendix_full_results.tex
\section{Full Results}
\label{app:full-results}

Tables~\ref{tab:full-wm} and~\ref{tab:full-comp} list the raw results of every model, intervention and strength level, on the working-memory tasks (Section~\ref{sec:memory-tasks}) and on the sentence-comprehension sets (Section~\ref{sec:comprehension}), together with the rise in WikiText-2 NLL of each run. All per-nat slopes and comparisons in the paper are computed from these values.

\input{latex_figs/tab_full_wm}
\input{latex_figs/tab_full_comp}

%% file: latex_figs/tab_full_wm.tex
\begin{table*}[p]
\centering
\scriptsize
\renewcommand{\arraystretch}{0.86}
\setlength{\tabcolsep}{5pt}
\begin{tabular}{@{}lrrrrrrr@{}}
\toprule
Run & $\Delta$NLL & Word probe & Sent.\ probe & Word recog. & Rev.\ digit span & Num.\ probe & Var.\ mapping \\
\midrule
\multicolumn{8}{@{}l}{\textbf{OLMo-2 7B} (base NLL 1.717)} \\
Base & -- & 99.9 & 100.0 & 100.0 & 7.0 & 98.4 & 91.8 \\
HP 0.9 & 0.016 & 98.9 & 99.9 & 100.0 & 8.0 & 96.8 & 90.6 \\
HP 0.75 & 0.058 & 99.0 & 99.8 & 100.0 & 5.0 & 93.8 & 94.4 \\
HP 0.5 & 0.231 & 99.6 & 97.8 & 99.8 & 5.0 & 91.8 & 91.6 \\
HP 0.25 & 0.582 & 80.2 & 73.8 & 83.0 & 3.0 & 69.2 & 68.4 \\
DP 0.9 & 0.214 & 99.5 & 99.8 & 100.0 & 5.0 & 96.9 & 89.6 \\
DP 0.75 & 0.259 & 99.7 & 99.6 & 100.0 & 5.0 & 97.3 & 94.8 \\
DP 0.5 & 0.413 & 97.7 & 99.3 & 99.9 & 4.0 & 83.2 & 91.2 \\
DP 0.25 & 0.644 & 75.0 & 67.6 & 99.7 & 3.0 & 66.8 & 77.8 \\
FFN 0.9 & 0.113 & 99.3 & 99.9 & 100.0 & 6.0 & 95.9 & 86.8 \\
FFN 0.75 & 0.267 & 99.4 & 99.9 & 99.9 & 5.0 & 94.9 & 88.6 \\
FFN 0.5 & 0.549 & 97.4 & 96.2 & 99.6 & 2.0 & 89.1 & 89.2 \\
FFN 0.25 & 0.962 & 75.5 & 80.4 & 97.1 & 3.0 & 59.7 & 84.2 \\
\midrule
\multicolumn{8}{@{}l}{\textbf{OLMo-2 13B} (base NLL 1.515)} \\
Base & -- & 100.0 & 100.0 & 100.0 & 9.0 & 99.9 & 99.8 \\
HP 0.9 & 0.007 & 100.0 & 99.9 & 100.0 & 9.0 & 99.8 & 99.6 \\
HP 0.75 & 0.047 & 100.0 & 99.8 & 100.0 & 9.0 & 99.8 & 99.2 \\
HP 0.5 & 0.192 & 99.9 & 99.1 & 100.0 & 7.0 & 99.5 & 95.8 \\
HP 0.25 & 0.497 & 99.0 & 90.9 & 91.6 & 3.0 & 87.1 & 73.8 \\
DP 0.9 & 0.275 & 100.0 & 99.9 & 100.0 & 8.0 & 98.7 & 99.0 \\
DP 0.75 & 0.446 & 100.0 & 99.5 & 100.0 & 5.0 & 95.6 & 93.0 \\
DP 0.5 & 0.573 & 99.3 & 95.8 & 100.0 & 4.0 & 88.0 & 86.6 \\
DP 0.25 & 0.788 & 72.5 & 74.3 & 99.9 & 3.0 & 67.7 & 87.4 \\
FFN 0.9 & 0.152 & 100.0 & 100.0 & 100.0 & 9.0 & 98.6 & 99.2 \\
FFN 0.75 & 0.363 & 100.0 & 99.7 & 100.0 & 7.0 & 99.2 & 99.0 \\
FFN 0.5 & 0.725 & 99.2 & 99.2 & 99.9 & 5.0 & 86.5 & 95.6 \\
FFN 0.25 & 1.143 & 82.3 & 90.7 & 99.6 & 4.0 & 65.5 & 84.8 \\
\midrule
\multicolumn{8}{@{}l}{\textbf{Qwen3 4B} (base NLL 1.943)} \\
Base & -- & 100.0 & 100.0 & 100.0 & 12.0 & 100.0 & 99.8 \\
HP 0.9 & 0.020 & 100.0 & 99.9 & 100.0 & 7.0 & 98.5 & 97.6 \\
HP 0.75 & 0.072 & 100.0 & 99.8 & 100.0 & 7.0 & 97.6 & 95.0 \\
HP 0.5 & 0.213 & 99.8 & 98.0 & 99.1 & 5.0 & 84.8 & 90.0 \\
HP 0.25 & 0.690 & 48.4 & 55.8 & 55.5 & 0.0 & 48.1 & 45.8 \\
DP 0.9 & 0.058 & 100.0 & 99.9 & 100.0 & 10.0 & 99.3 & 98.8 \\
DP 0.75 & 0.128 & 100.0 & 99.5 & 100.0 & 9.0 & 99.4 & 97.4 \\
DP 0.5 & 0.281 & 96.7 & 96.9 & 99.9 & 5.0 & 94.1 & 77.6 \\
DP 0.25 & 0.893 & 52.5 & 50.0 & 86.1 & 0.0 & 55.0 & 61.2 \\
FFN 0.9 & 0.050 & 100.0 & 100.0 & 100.0 & 10.0 & 99.8 & 99.0 \\
FFN 0.75 & 0.150 & 100.0 & 99.9 & 100.0 & 9.0 & 99.8 & 98.2 \\
FFN 0.5 & 0.359 & 99.5 & 97.1 & 99.9 & 6.0 & 96.7 & 94.2 \\
FFN 0.25 & 0.688 & 94.2 & 81.9 & 99.9 & 2.0 & 73.6 & 84.2 \\
\midrule
\multicolumn{8}{@{}l}{\textbf{Qwen3 8B} (base NLL 1.825)} \\
Base & -- & 100.0 & 100.0 & 100.0 & 15.0 & 100.0 & 99.8 \\
HP 0.9 & 0.026 & 100.0 & 100.0 & 100.0 & 7.0 & 99.5 & 98.6 \\
HP 0.75 & 0.085 & 100.0 & 99.9 & 100.0 & 6.0 & 97.4 & 96.4 \\
HP 0.5 & 0.282 & 97.1 & 94.8 & 70.3 & 5.0 & 55.1 & 66.4 \\
HP 0.25 & 0.665 & 56.6 & 58.2 & 51.2 & 0.0 & 47.4 & 48.8 \\
DP 0.9 & 0.067 & 100.0 & 100.0 & 100.0 & 12.0 & 99.9 & 99.4 \\
DP 0.75 & 0.180 & 100.0 & 99.8 & 100.0 & 9.0 & 99.8 & 96.4 \\
DP 0.5 & 0.414 & 77.9 & 95.8 & 99.9 & 5.0 & 81.6 & 92.4 \\
DP 0.25 & 0.814 & 53.4 & 58.0 & 95.0 & 3.0 & 54.7 & 67.0 \\
FFN 0.9 & 0.055 & 100.0 & 100.0 & 100.0 & 13.0 & 99.9 & 99.4 \\
FFN 0.75 & 0.132 & 100.0 & 99.9 & 100.0 & 10.0 & 99.6 & 98.6 \\
FFN 0.5 & 0.304 & 100.0 & 99.0 & 100.0 & 7.0 & 98.4 & 94.0 \\
FFN 0.25 & 0.580 & 76.2 & 82.0 & 99.9 & 3.0 & 76.7 & 87.8 \\
\midrule
\multicolumn{8}{@{}l}{\textbf{Qwen3 14B} (base NLL 1.735)} \\
Base & -- & 100.0 & 100.0 & 100.0 & 20.0 & 100.0 & 99.8 \\
HP 0.9 & 0.018 & 100.0 & 100.0 & 100.0 & 13.0 & 99.9 & 99.8 \\
HP 0.75 & 0.064 & 100.0 & 100.0 & 99.8 & 7.0 & 99.4 & 97.6 \\
HP 0.5 & 0.219 & 98.5 & 98.5 & 90.1 & 5.0 & 67.8 & 88.6 \\
HP 0.25 & 0.553 & 59.8 & 60.8 & 58.3 & 0.0 & 48.7 & 60.4 \\
DP 0.9 & 0.070 & 100.0 & 100.0 & 100.0 & 15.0 & 100.0 & 99.0 \\
DP 0.75 & 0.174 & 100.0 & 99.9 & 100.0 & 10.0 & 99.9 & 98.4 \\
DP 0.5 & 0.385 & 99.6 & 99.1 & 100.0 & 5.0 & 96.0 & 94.2 \\
DP 0.25 & 0.769 & 65.0 & 66.4 & 98.4 & 2.0 & 60.6 & 69.6 \\
FFN 0.9 & 0.068 & 100.0 & 100.0 & 100.0 & 17.0 & 100.0 & 99.2 \\
FFN 0.75 & 0.202 & 100.0 & 100.0 & 100.0 & 11.0 & 99.9 & 99.4 \\
FFN 0.5 & 0.483 & 100.0 & 99.9 & 100.0 & 5.0 & 99.4 & 94.2 \\
FFN 0.25 & 0.917 & 98.2 & 85.9 & 100.0 & 5.0 & 82.2 & 84.0 \\
\bottomrule
\end{tabular}
\caption{Results of every model and run on the working-memory tasks. \emph{Run}: intervention and keep ratio $\rho$ (HP: head pruning; DP: down-projection; FFN: FFN dropout). $\Delta$NLL: rise in WikiText-2 test NLL (nats per token) over the base model. Item-recognition tasks (word, sentence and number probe, word recognition): AUC $\times 100$. Reverse digit span: longest span recalled exactly on at least half the trials, in digits. Variable mapping: 4-option accuracy (\%). --: run not available.}
\label{tab:full-wm}
\end{table*}

%% file: latex_figs/tab_full_comp.tex
\begin{table*}[p]
\centering
\scriptsize
\renewcommand{\arraystretch}{0.86}
\setlength{\tabcolsep}{4pt}
\begin{tabular}{@{}lrrrrr>{\bfseries}rrrrrr>{\bfseries}r@{}}
\toprule
 & & & \multicolumn{4}{c}{WM sentences} & \multicolumn{6}{c}{Non-WM sentences} \\
\cmidrule(lr){4-7}\cmidrule(lr){8-13}
Run & $\Delta$NLL & Basic & Emb. & \#NPs & Sim. & WM & Cata. & It-cl. & Ps.-cl. & Pass. & Rare & Non-WM \\
\midrule
\multicolumn{13}{@{}l}{\textbf{OLMo-2 7B} (base NLL 1.717)} \\
Base & -- & 100.0 & 84.7 & 95.8 & 96.9 & 91.0 & 100.0 & 100.0 & 97.6 & 100.0 & 89.0 & 97.9 \\
HP 0.9 & 0.016 & 100.0 & 77.5 & 89.2 & 92.1 & 84.7 & 100.0 & 100.0 & 95.2 & 100.0 & 93.9 & 98.2 \\
HP 0.75 & 0.058 & 100.0 & 63.1 & 66.2 & 73.1 & 67.2 & 100.0 & 90.0 & 89.3 & 100.0 & 95.1 & 95.9 \\
HP 0.5 & 0.231 & 100.0 & 57.8 & 66.2 & 61.7 & 60.7 & 96.1 & 68.8 & 90.5 & 90.9 & 85.4 & 88.3 \\
HP 0.25 & 0.582 & 97.0$^\dagger$ & 50.8 & 50.4 & 50.0 & 50.4 & 79.4 & 50.0 & 61.9 & 54.5 & 59.8 & 64.6 \\
DP 0.9 & 0.214 & 100.0 & 82.2 & 96.7 & 92.1 & 88.2 & 100.0 & 100.0 & 94.0 & 95.5 & 89.0 & 96.5 \\
DP 0.75 & 0.259 & 100.0 & 78.4 & 91.2 & 82.1 & 82.0 & 99.4 & 100.0 & 94.0 & 97.7 & 92.7 & 97.3 \\
DP 0.5 & 0.413 & 84.0$^\dagger$ & 50.0 & 50.0 & 50.0 & 50.0 & 73.3 & 50.0 & 50.0 & 50.0 & 51.2 & 58.4 \\
DP 0.25 & 0.644 & 67.0$^\dagger$ & 50.0 & 50.0 & 50.0 & 50.0 & 50.0 & 50.0 & 50.0 & 50.0 & 50.0 & 50.0 \\
FFN 0.9 & 0.113 & 100.0 & 80.6 & 93.8 & 92.1 & 87.0 & 99.4 & 98.8 & 95.2 & 100.0 & 95.1 & 98.1 \\
FFN 0.75 & 0.267 & 100.0 & 82.3 & 95.4 & 94.2 & 88.8 & 98.9 & 98.8 & 95.2 & 98.9 & 91.5 & 97.1 \\
FFN 0.5 & 0.549 & 99.0 & 74.7 & 80.8 & 66.7 & 72.9 & 95.0 & 98.8 & 89.3 & 71.6 & 62.2 & 85.4 \\
FFN 0.25 & 0.962 & 65.0$^\dagger$ & 49.5 & 50.0 & 50.0 & 49.8 & 71.1 & 50.0 & 58.3 & 51.1 & 58.5 & 60.3 \\
\midrule
\multicolumn{13}{@{}l}{\textbf{OLMo-2 13B} (base NLL 1.515)} \\
Base & -- & 100.0 & 90.5 & 98.8 & 97.5 & 94.4 & 100.0 & 100.0 & 100.0 & 100.0 & 93.9 & 99.0 \\
HP 0.9 & 0.007 & 100.0 & 90.8 & 96.2 & 97.9 & 94.3 & 100.0 & 100.0 & 98.8 & 100.0 & 96.3 & 99.2 \\
HP 0.75 & 0.047 & 100.0 & 86.7 & 95.8 & 96.5 & 91.8 & 100.0 & 100.0 & 98.8 & 98.9 & 96.3 & 99.0 \\
HP 0.5 & 0.192 & 100.0 & 81.2 & 87.9 & 85.2 & 83.8 & 100.0 & 91.2 & 92.9 & 98.9 & 95.1 & 96.5 \\
HP 0.25 & 0.497 & 100.0 & 59.7 & 73.8 & 49.6 & 58.6 & 96.1 & 87.5 & 89.3 & 77.3 & 82.9 & 88.3 \\
DP 0.9 & 0.275 & 100.0 & 82.0 & 97.1 & 84.0 & 85.4 & 99.4 & 100.0 & 100.0 & 96.6 & 91.5 & 97.9 \\
DP 0.75 & 0.446 & 100.0 & 81.9 & 91.2 & 83.5 & 84.1 & 99.4 & 100.0 & 96.4 & 95.5 & 95.1 & 97.7 \\
DP 0.5 & 0.573 & 100.0 & 79.2 & 93.8 & 77.5 & 81.2 & 100.0 & 97.5 & 97.6 & 75.0 & 89.0 & 93.2 \\
DP 0.25 & 0.788 & 96.0 & 62.0 & 79.6 & 59.6 & 64.3 & 96.1 & 73.8 & 85.7 & 64.8 & 82.9 & 83.5 \\
FFN 0.9 & 0.152 & 100.0 & 86.2 & 94.6 & 97.3 & 91.6 & 100.0 & 100.0 & 98.8 & 100.0 & 97.6 & 99.4 \\
FFN 0.75 & 0.363 & 100.0 & 77.2 & 89.2 & 91.7 & 84.4 & 100.0 & 100.0 & 97.6 & 100.0 & 96.3 & 99.0 \\
FFN 0.5 & 0.725 & 100.0 & 69.1 & 80.4 & 75.4 & 73.3 & 98.3 & 91.2 & 95.2 & 97.7 & 90.2 & 95.3 \\
FFN 0.25 & 1.143 & 97.0 & 62.2 & 73.3 & 57.1 & 62.4 & 81.7 & 81.2 & 79.8 & 69.3 & 67.1 & 76.8 \\
\midrule
\multicolumn{13}{@{}l}{\textbf{Qwen3 4B} (base NLL 1.943)} \\
Base & -- & 98.0 & 79.4 & 97.5 & 80.8 & 83.1 & 92.2 & 100.0 & 100.0 & 96.6 & 79.3 & 93.4 \\
HP 0.9 & 0.020 & 100.0 & 78.6 & 82.1 & 79.2 & 79.4 & 100.0 & 97.5 & 96.4 & 96.6 & 98.8 & 98.2 \\
HP 0.75 & 0.072 & 100.0 & 78.9 & 86.2 & 72.3 & 77.9 & 99.4 & 100.0 & 95.2 & 97.7 & 98.8 & 98.4 \\
HP 0.5 & 0.213 & 99.0 & 61.1 & 66.2 & 59.2 & 61.3 & 96.7 & 76.2 & 94.0 & 83.0 & 95.1 & 90.5 \\
HP 0.25 & 0.690 & 79.0$^\dagger$ & 49.4 & 54.2 & 51.0 & 50.8 & 63.9 & 53.8 & 57.1 & 59.1 & 53.7 & 58.8 \\
DP 0.9 & 0.058 & 100.0 & 67.2 & 95.0 & 74.8 & 74.8 & 94.4 & 100.0 & 98.8 & 77.3 & 68.3 & 88.9 \\
DP 0.75 & 0.128 & 100.0 & 75.0 & 92.9 & 74.0 & 77.8 & 100.0 & 100.0 & 97.6 & 92.0 & 89.0 & 96.5 \\
DP 0.5 & 0.281 & 99.0 & 58.8 & 79.6 & 59.4 & 62.6 & 88.3 & 90.0 & 90.5 & 84.1 & 81.7 & 87.2 \\
DP 0.25 & 0.893 & 59.0$^\dagger$ & 49.1 & 52.9 & 50.2 & 50.1 & 62.8 & 50.0 & 51.2 & 43.2 & 50.0 & 53.5 \\
FFN 0.9 & 0.050 & 100.0 & 74.1 & 85.4 & 83.8 & 79.5 & 99.4 & 96.2 & 94.0 & 96.6 & 96.3 & 97.1 \\
FFN 0.75 & 0.150 & 95.0 & 63.6 & 74.2 & 77.1 & 70.2 & 96.1 & 98.8 & 91.7 & 92.0 & 93.9 & 94.7 \\
FFN 0.5 & 0.359 & 100.0 & 73.9 & 96.2 & 75.6 & 78.5 & 95.6 & 88.8 & 90.5 & 88.6 & 73.2 & 88.9 \\
FFN 0.25 & 0.688 & 86.0 & 58.0 & 72.1 & 54.0 & 59.0 & 78.9 & 73.8 & 73.8 & 63.6 & 62.2 & 72.0 \\
\midrule
\multicolumn{13}{@{}l}{\textbf{Qwen3 8B} (base NLL 1.825)} \\
Base & -- & 100.0 & 84.8 & 98.3 & 87.7 & 88.2 & 100.0 & 100.0 & 98.8 & 100.0 & 93.9 & 98.8 \\
HP 0.9 & 0.026 & 100.0 & 85.9 & 86.7 & 86.9 & 86.4 & 100.0 & 98.8 & 97.6 & 98.9 & 95.1 & 98.4 \\
HP 0.75 & 0.085 & 100.0 & 81.6 & 97.1 & 79.4 & 83.5 & 100.0 & 98.8 & 96.4 & 98.9 & 95.1 & 98.2 \\
HP 0.5 & 0.282 & 99.0 & 58.6 & 65.8 & 59.8 & 60.3 & 92.8 & 67.5 & 86.9 & 80.7 & 87.8 & 85.0 \\
HP 0.25 & 0.665 & 50.0$^\dagger$ & 50.0 & 50.0 & 50.0 & 50.0 & 48.3 & 50.0 & 50.0 & 50.0 & 50.0 & 49.4 \\
DP 0.9 & 0.067 & 100.0 & 78.8 & 83.8 & 88.5 & 83.1 & 99.4 & 95.0 & 96.4 & 98.9 & 93.9 & 97.3 \\
DP 0.75 & 0.180 & 100.0 & 75.8 & 81.2 & 80.0 & 78.2 & 99.4 & 100.0 & 97.6 & 97.7 & 96.3 & 98.4 \\
DP 0.5 & 0.414 & 99.0 & 66.7 & 83.8 & 63.5 & 68.6 & 95.0 & 93.8 & 91.7 & 92.0 & 79.3 & 91.2 \\
DP 0.25 & 0.814 & 51.0$^\dagger$ & 50.0 & 50.0 & 50.0 & 50.0 & 52.2 & 50.0 & 50.0 & 50.0 & 50.0 & 50.8 \\
FFN 0.9 & 0.055 & 100.0 & 85.8 & 95.8 & 87.3 & 88.1 & 99.4 & 98.8 & 97.6 & 98.9 & 97.6 & 98.6 \\
FFN 0.75 & 0.132 & 100.0 & 82.3 & 88.3 & 86.5 & 84.9 & 98.9 & 97.5 & 95.2 & 98.9 & 96.3 & 97.7 \\
FFN 0.5 & 0.304 & 100.0$^\dagger$ & 53.3 & 50.0 & 50.6 & 51.8 & 81.1 & 52.5 & 76.2 & 67.0 & 54.9 & 69.3 \\
FFN 0.25 & 0.580 & 93.0$^\dagger$ & 50.6 & 55.0 & 51.7 & 51.8 & 77.8 & 50.0 & 61.9 & 67.0 & 54.9 & 65.4 \\
\midrule
\multicolumn{13}{@{}l}{\textbf{Qwen3 14B} (base NLL 1.735)} \\
Base & -- & 99.0 & 90.3 & 99.2 & 95.0 & 93.5 & 99.4 & 100.0 & 100.0 & 100.0 & 90.2 & 98.2 \\
HP 0.9 & 0.018 & 100.0 & 89.5 & 97.5 & 91.9 & 91.8 & 100.0 & 98.8 & 100.0 & 100.0 & 92.7 & 98.6 \\
HP 0.75 & 0.064 & 100.0 & 85.5 & 89.6 & 80.8 & 84.6 & 100.0 & 96.2 & 98.8 & 95.5 & 92.7 & 97.3 \\
HP 0.5 & 0.219 & 99.0 & 66.9 & 79.6 & 68.5 & 69.7 & 98.3 & 88.8 & 95.2 & 88.6 & 82.9 & 92.2 \\
HP 0.25 & 0.553 & 88.0$^\dagger$ & 50.5 & 50.4 & 52.7 & 51.2 & 66.1 & 52.5 & 54.8 & 62.5 & 59.8 & 60.5 \\
DP 0.9 & 0.070 & 100.0 & 83.3 & 99.2 & 86.2 & 87.1 & 100.0 & 100.0 & 100.0 & 92.0 & 91.5 & 97.3 \\
DP 0.75 & 0.174 & 100.0 & 85.3 & 97.1 & 85.2 & 87.4 & 100.0 & 100.0 & 96.4 & 92.0 & 92.7 & 96.9 \\
DP 0.5 & 0.385 & 100.0 & 77.5 & 92.1 & 81.0 & 81.3 & 99.4 & 98.8 & 96.4 & 85.2 & 79.3 & 93.2 \\
DP 0.25 & 0.769 & 51.0$^\dagger$ & 52.5 & 50.0 & 49.8 & 51.1 & 62.8 & 53.8 & 52.4 & 52.3 & 53.7 & 56.4 \\
FFN 0.9 & 0.068 & 100.0 & 79.2 & 84.6 & 90.4 & 84.1 & 99.4 & 98.8 & 96.4 & 98.9 & 96.3 & 98.2 \\
FFN 0.75 & 0.202 & 100.0 & 85.2 & 92.9 & 84.0 & 86.1 & 99.4 & 100.0 & 100.0 & 98.9 & 91.5 & 98.2 \\
FFN 0.5 & 0.483 & 77.0$^\dagger$ & 50.0 & 50.4 & 50.0 & 50.1 & 50.0 & 52.5 & 59.5 & 51.1 & 50.0 & 52.1 \\
FFN 0.25 & 0.917 & 58.0$^\dagger$ & 50.0 & 50.0 & 50.0 & 50.0 & 56.1 & 50.0 & 50.0 & 50.0 & 50.0 & 52.1 \\
\bottomrule
\end{tabular}
\caption{Comprehension accuracy (\%) of every model and run, averaged over the eight prompts. \emph{Run} and $\Delta$NLL as in Table~\ref{tab:full-wm}. \emph{Basic}: baseline sentences. WM sets (Emb.: embedding depth; \#NPs: number of intervening NPs; Sim.: similarity-based interference): all conditions beyond the set's easiest one, pooled by items; \emph{WM}: the three sets pooled. Non-WM sets (cataphora, it-cleft, pseudo-cleft, passive, rare words): the difficult member of each pair; \emph{Non-WM}: the five sets pooled. $^\dagger$: collapsed run (near-constant answers, failure on the basic sentences, or a category within 3 points of chance), excluded from the regression analyses.}
\label{tab:full-comp}
\end{table*}

%% file: appendix_material_construction.tex
\section{Sentence Comprehension: Experimental and Statistical Details}
\label{app:sentence-comprehension}

This appendix provides additional details on the sentence
comprehension materials, evaluation procedure, and statistical
analyses reported in Section~\ref{sec:comprehension}.

\subsection{Experimental Material}
\label{app:comprehension-material}

We probe sentence comprehension using yes/no questions over
three categories of materials: baseline sentences,
working-memory sentences, and non-working-memory contrast
sentences. Examples of the materials are provided in
Table~\ref{tab:contrast-sentences}, and one full example item per set,
with all its questions, in Appendix~\ref{app:sentence-examples}.

\paragraph{Baseline sentences.}
These are simple sentences that pose no substantial
comprehension difficulty to human readers. For example:
\emph{``The sky is clear and blue today.''}
Accuracy on these sentences measures whether a model can
perform the question-answering task itself.

\paragraph{Working-memory sentences.}
These sentences target two sources of working-memory load:
embedding depth and interference.

\emph{Embedding depth} increases the number of syntactic
dependencies that must be maintained simultaneously.
The conditions range from two coordinated clauses, through
subject and object relative clauses, to double right-branching
and, finally, double center-embedded relative clauses.

\emph{Interference} makes retrieval of the correct noun phrase
more difficult by introducing competing noun phrases with
similar features. We manipulate interference along two
dimensions. First, we vary the number of intervening noun
phrases between a subject and its verb, from one to four.
Second, we vary the similarity between the head noun and a
competing noun phrase by gradually introducing up to three
shared features: number, gender, and occupation.

Each manipulation includes graded difficulty levels, allowing
us to measure how comprehension changes as working-memory
demands increase.

\paragraph{Non-working-memory contrast sentences.}
These materials test whether an intervention selectively
affects working-memory-intensive comprehension or instead
causes a more general degradation on difficult sentences.
They cover two types of difficulty unrelated to working-memory
load: non-canonical word order (cataphora, it-clefts,
pseudo-clefts, and passives) and lexical frequency (rare
words).

Each difficult sentence is matched with a control sentence
expressing the same proposition, allowing us to isolate the
effect of the construction itself. The passive set contains
only plausible events.

\subsection{Prompting and Evaluation}
\label{app:comprehension-setup}

We use few-shot prompting, where each example consists of
a sentence, a question, and the corresponding correct answer.
The few-shot examples do not contain any of the constructions
used in the evaluation materials, preventing the model from
learning the tested structures through in-context examples.

Each model is evaluated under eight prompt configurations,
obtained by combining two system prompts with four example
orderings. We extract the probabilities of the correct and
incorrect answer tokens and average the results across the
eight prompts where appropriate.

\subsection{Statistical Analysis}
\label{app:comprehension-statistics}

\subsubsection{Intervention Effects Relative to Language-Modelling Damage}

As in the working-memory analysis, we compare interventions
at matched levels of general language-modelling damage.
For each intervention, we measure the increase in WikiText-2
NLL relative to the corresponding unmodified base model,
$\Delta\mathrm{NLL}$, and the decline in comprehension
accuracy, $\Delta\mathrm{Acc}$, in percentage points.

We summarize the relationship between the two quantities
using the least-squares slope through the origin:
\begin{equation}
\beta =
\frac{
\sum_{\ell}
\Delta\mathrm{NLL}_{\ell}
\Delta\mathrm{Acc}_{\ell}
}{
\sum_{\ell}
\Delta\mathrm{NLL}_{\ell}^{2}
}.
\label{eq:comprehension-slope}
\end{equation}

Here, $\ell$ indexes intervention severity levels.
A larger slope indicates a greater comprehension cost
per nat of language-modelling damage.

We estimate separate slopes for WM and non-WM sentences.
For the WM analysis, we additionally compute separate
slopes for each of the three working-memory sets.

\subsubsection{Measuring Selectivity}

A larger comprehension decline on WM sentences does not
necessarily imply a selective impairment: the intervention
might simply degrade comprehension more generally.
We therefore quantify selectivity as the difference between
the WM and non-WM slopes:
\begin{equation}
S = \beta_{\mathrm{WM}}-\beta_{\mathrm{non-WM}}.
\label{eq:comprehension-selectivity}
\end{equation}

A positive value indicates that the intervention produces
a greater comprehension cost on working-memory-intensive
sentences than on the non-WM contrast sentences, per nat
of language-modelling damage.

For the detailed statistical comparisons, we use the
sign-test procedure described in
Section~\ref{sec:wm-impact}. Each cell corresponds to
one model and one of the three working-memory sets,
yielding 15 model--task pairs. For selectivity, each
cell's value is the slope for that working-memory set
minus the slope for the pooled non-WM sentences from
the same model and intervention.

\subsubsection{Collapsed Runs}

At the strongest intervention levels, some models cease
to perform the task meaningfully: they produce nearly
constant answers or fall to chance performance. In these
cases, the observed decline is constrained by the
performance floor rather than reflecting the intervention's
effect on otherwise functional comprehension.

We identify 14 collapsed runs out of the 80 intervened
models and exclude them from all regression fits. Eleven
occur at $\rho=0.25$, while the remaining three occur
at $\rho=0.5$: OLMo-2 7B with the residual-stream
bottleneck, and Qwen3 8B and 14B with FFN dropout.

For the remaining runs, accuracy on baseline sentences
declines by at most 12 percentage points, and in most
cases does not decline at all. WM sentences are less
accurate than non-WM sentences in 65 of these runs,
with an average difference of 9.7 percentage points.

\subsubsection{Pairwise Statistical Comparisons}

We use one-sided exact sign tests to compare interventions,
counting ties against the intervention hypothesized to
have the larger effect.

Head pruning produces a greater per-nat comprehension
decline on WM sentences than both FFN dropout and the
residual-stream bottleneck in all 15 model--task cells
($p=3.1\times10^{-5}$) and all five models ($p=0.031$).

Its selectivity is likewise greater than that of both
interventions in all 15 cells and all five models.

In contrast to the working-memory task results, the
residual-stream bottleneck cannot be reliably distinguished
from FFN dropout in sentence comprehension. The former
exceeds the latter in three of five models for the WM
comprehension decline and four of five models for
selectivity ($p\geq0.19$).

As in the working-memory analysis, the 15 model--task
comparisons are not fully independent, since tasks within
a model share the same underlying checkpoint. The
model-level comparisons provide a complementary
comparison across the five models.

\subsubsection{A Conservative Measure of Selectivity}

The base models are already less accurate on WM sentences
(83--94\%) than on non-WM sentences (94--99\%). Consequently,
measuring intervention-induced declines in percentage
points leaves less room for further deterioration on
WM sentences, potentially biasing the selectivity measure
against finding a larger WM effect.

As a robustness check, we normalize each accuracy decline
by the corresponding base model's accuracy above chance.
This expresses the intervention-induced decline as a
fraction of the model's available performance above chance.

The resulting measure preserves the same intervention
ranking: head pruning remains the most selective
intervention in every model.

%% file: appendix_sentence_examples.tex
\section{Example Items and Questions}
\label{app:sentence-examples}

Tables~\ref{tab:example-basic}--\ref{tab:example-rare} give, for every sentence set whose results we report, one example item in each of its conditions, together with all the yes/no questions we ask about it and their correct answers. Within an item, the questions probe the same relations in every condition, so that differences in accuracy between conditions reflect the sentence rather than the question. In every set, about half of the questions (50--52\%) have the answer \emph{yes}.

\begin{table}[t]
\centering
\small
\begin{tabularx}{\columnwidth}{@{}X>{\raggedright\arraybackslash}p{3.3cm}@{}}
\toprule
Sentence & Question (answer) \\
\midrule
The sky is clear and blue today. & Is the sky blue? \hfill \emph{Yes} \\
A small cat is sitting on a wooden chair. & Is the cat on a chair? \hfill \emph{Yes} \\
The cat is sleeping on the red sofa. & Is the sofa blue? \hfill \emph{No} \\
The soup is very hot and steam is rising. & Is the soup cold? \hfill \emph{No} \\
\bottomrule
\end{tabularx}
\caption{Baseline sentences: four examples (of 100). Each sentence has a single question.}
\label{tab:example-basic}
\end{table}

\begin{table*}[t]
\centering
\small
\begin{tabularx}{\textwidth}{@{}p{2.9cm}X>{\raggedright\arraybackslash}p{6.3cm}@{}}
\toprule
Condition & Sentence & Questions (correct answer) \\
\midrule
No embedding & The reporter attacked the senator. The reporter resigned. & Did the reporter attack the senator? \hfill \emph{Yes} \newline Did the senator attack the reporter? \hfill \emph{No} \newline Did the reporter resign? \hfill \emph{Yes} \newline Did the senator resign? \hfill \emph{No} \\
\midrule
Subject relative & The reporter that attacked the senator resigned. & Did the reporter attack the senator? \hfill \emph{Yes} \newline Did the senator attack the reporter? \hfill \emph{No} \newline Did the reporter resign? \hfill \emph{Yes} \newline Did the senator resign? \hfill \emph{No} \\
\midrule
Object relative & The reporter that the senator attacked resigned. & Did the senator attack the reporter? \hfill \emph{Yes} \newline Did the reporter attack the senator? \hfill \emph{No} \newline Did the reporter resign? \hfill \emph{Yes} \newline Did the senator resign? \hfill \emph{No} \\
\midrule
Double right-branching & The reporter that attacked the senator that the editor praised resigned. & Did the reporter attack the senator? \hfill \emph{Yes} \newline Did the senator attack the reporter? \hfill \emph{No} \newline Did the reporter resign? \hfill \emph{Yes} \newline Did the senator resign? \hfill \emph{No} \\
\midrule
Double center-embedding & The reporter that the senator that the editor praised attacked resigned. & Did the senator attack the reporter? \hfill \emph{Yes} \newline Did the reporter attack the senator? \hfill \emph{No} \newline Did the reporter resign? \hfill \emph{Yes} \newline Did the senator resign? \hfill \emph{No} \\
\bottomrule
\end{tabularx}
\caption{Embedding depth: one example item (of 40) in each condition, with every question asked about it. Working-memory set. The first condition is the set's easiest one; the other four are the WM sentences.}
\label{tab:example-emb}
\end{table*}

\begin{table*}[t]
\centering
\small
\begin{tabularx}{\textwidth}{@{}p{2.9cm}X>{\raggedright\arraybackslash}p{6.3cm}@{}}
\toprule
Condition & Sentence & Questions (correct answer) \\
\midrule
1 NP & The nurse greeted the visitor. & Did the nurse greet the visitor? \hfill \emph{Yes} \newline Did the teacher greet the visitor? \hfill \emph{No} \\
\midrule
2 NPs & The nurse beside the teacher greeted the visitor. & Did the nurse greet the visitor? \hfill \emph{Yes} \newline Did the teacher greet the visitor? \hfill \emph{No} \\
\midrule
3 NPs & The nurse beside the teacher near the waitress greeted the visitor. & Did the nurse greet the visitor? \hfill \emph{Yes} \newline Did the visitor greet the nurse? \hfill \emph{No} \\
\midrule
4 NPs & The nurse beside the teacher near the waitress behind the maid greeted the visitor. & Did the nurse greet the visitor? \hfill \emph{Yes} \newline Did the teacher greet the visitor? \hfill \emph{No} \\
\bottomrule
\end{tabularx}
\caption{Interference: number of NPs: one example item (of 40) in each condition, with every question asked about it. Working-memory set. The first condition is the set's easiest one; the other three are the WM sentences. Every condition has one \emph{yes} question about the subject; its \emph{no} question is, depending on the item, either about an intervening NP as the subject or about the reversed roles.}
\label{tab:example-nps}
\end{table*}

\begin{table*}[t]
\centering
\small
\begin{tabularx}{\textwidth}{@{}p{2.9cm}X>{\raggedright\arraybackslash}p{6.3cm}@{}}
\toprule
Condition & Sentence & Questions (correct answer) \\
\midrule
0 shared features & The waitress that the policemen praised greeted the customer. & Did the policemen praise the waitress? \hfill \emph{Yes} \newline Did the waitress praise the policemen? \hfill \emph{No} \newline Did the waitress greet the customer? \hfill \emph{Yes} \newline Did the policemen greet the customer? \hfill \emph{No} \\
\midrule
1 shared feature & The waitress that the policeman praised greeted the customer. & Did the policeman praise the waitress? \hfill \emph{Yes} \newline Did the waitress praise the policeman? \hfill \emph{No} \newline Did the waitress greet the customer? \hfill \emph{Yes} \newline Did the policeman greet the customer? \hfill \emph{No} \\
\midrule
2 shared features & The waitress that the host praised greeted the customer. & Did the host praise the waitress? \hfill \emph{Yes} \newline Did the waitress praise the host? \hfill \emph{No} \newline Did the waitress greet the customer? \hfill \emph{Yes} \newline Did the host greet the customer? \hfill \emph{No} \\
\midrule
3 shared features & The waitress that the hostess praised greeted the customer. & Did the hostess praise the waitress? \hfill \emph{Yes} \newline Did the waitress praise the hostess? \hfill \emph{No} \newline Did the waitress greet the customer? \hfill \emph{Yes} \newline Did the hostess greet the customer? \hfill \emph{No} \\
\bottomrule
\end{tabularx}
\caption{Interference: similarity: one example item (of 40) in each condition, with every question asked about it. Working-memory set. The intervening noun shares 0 to 3 features (number, gender, occupation) with the head noun. The first condition is the set's easiest one; the other three are the WM sentences.}
\label{tab:example-sim}
\end{table*}

\begin{table*}[t]
\centering
\small
\begin{tabularx}{\textwidth}{@{}p{2.9cm}X>{\raggedright\arraybackslash}p{6.3cm}@{}}
\toprule
Condition & Sentence & Questions (correct answer) \\
\midrule
Control (no cataphora) & After Daniel had unpacked the heavy boxes from the moving truck in the driveway, he collapsed onto the couch in the living room. & Did Daniel unpack boxes from a moving truck? \hfill \emph{Yes} \newline Did Daniel collapse onto a chair in the kitchen? \hfill \emph{No} \\
\midrule
Cataphora & After he had unpacked the heavy boxes from the moving truck in the driveway, Daniel collapsed onto the couch in the living room. & Did Daniel unpack boxes from a moving truck? \hfill \emph{Yes} \newline Did Daniel collapse onto a chair in the kitchen? \hfill \emph{No} \\
\bottomrule
\end{tabularx}
\caption{Cataphora: one example item (of 90) in each condition, with every question asked about it. Non-WM set.}
\label{tab:example-cata}
\end{table*}

\begin{table*}[t]
\centering
\small
\begin{tabularx}{\textwidth}{@{}p{2.9cm}X>{\raggedright\arraybackslash}p{6.3cm}@{}}
\toprule
Condition & Sentence & Questions (correct answer) \\
\midrule
Control (simple) & The gardener greeted the mailman. & Did the gardener greet the mailman? \hfill \emph{Yes} \newline Did the mailman greet the gardener? \hfill \emph{No} \\
\midrule
It-cleft & It was the gardener who greeted the mailman. & Did the gardener greet the mailman? \hfill \emph{Yes} \newline Did the mailman greet the gardener? \hfill \emph{No} \\
\bottomrule
\end{tabularx}
\caption{It-cleft: one example item (of 40) in each condition, with every question asked about it. Non-WM set.}
\label{tab:example-itcl}
\end{table*}

\begin{table*}[t]
\centering
\small
\begin{tabularx}{\textwidth}{@{}p{2.9cm}X>{\raggedright\arraybackslash}p{6.3cm}@{}}
\toprule
Condition & Sentence & Questions (correct answer) \\
\midrule
Control (simple) & The chef prepared the salmon. & Did the chef prepare the salmon? \hfill \emph{Yes} \newline Did the chef prepare the soup? \hfill \emph{No} \\
\midrule
Pseudo-cleft & What the chef prepared was the salmon. & Did the chef prepare the salmon? \hfill \emph{Yes} \newline Did the chef prepare the soup? \hfill \emph{No} \\
\bottomrule
\end{tabularx}
\caption{Pseudo-cleft: one example item (of 42) in each condition, with every question asked about it. Non-WM set.}
\label{tab:example-pscl}
\end{table*}

\begin{table*}[t]
\centering
\small
\begin{tabularx}{\textwidth}{@{}p{2.9cm}X>{\raggedright\arraybackslash}p{6.3cm}@{}}
\toprule
Condition & Sentence & Questions (correct answer) \\
\midrule
Control (active) & The dog bit the man. & Did the dog bite the man? \hfill \emph{Yes} \newline Did the man bite the dog? \hfill \emph{No} \\
\midrule
Passive & The man was bitten by the dog. & Did the dog bite the man? \hfill \emph{Yes} \newline Did the man bite the dog? \hfill \emph{No} \\
\bottomrule
\end{tabularx}
\caption{Passive: one example item (of 44) in each condition, with every question asked about it. Non-WM set. Only plausible events are used.}
\label{tab:example-pass}
\end{table*}

\begin{table*}[t]
\centering
\small
\begin{tabularx}{\textwidth}{@{}p{2.9cm}X>{\raggedright\arraybackslash}p{6.3cm}@{}}
\toprule
Condition & Sentence & Questions (correct answer) \\
\midrule
Control (common words) & The scholar annotated the old manuscript. & Did the language scholar annotate the manuscript? \hfill \emph{Yes} \newline Did the art expert annotate the painting? \hfill \emph{No} \\
\midrule
Rare words & The philologist annotated the palimpsest. & Did the language scholar annotate the manuscript? \hfill \emph{Yes} \newline Did the art expert annotate the painting? \hfill \emph{No} \\
\bottomrule
\end{tabularx}
\caption{Rare words: one example item (of 41) in each condition, with every question asked about it. Non-WM set.}
\label{tab:example-rare}
\end{table*}

%% file: appendix_stats_working_mem.tex
\section{Statistical Analysis of Working-Memory Impairments}
\label{app:wm-statistics}

This appendix describes how we compare the working-memory costs
of different interventions while accounting for their effects
on general language-modelling performance.

\subsection{Working-Memory Cost per Unit of Language-Modelling Damage}

For each model, intervention, and task, we quantify the
working-memory cost of language-modelling damage using the
least-squares slope through the origin across intervention
severity levels:
\begin{equation}
\beta =
\frac{
\sum_{\ell}
\Delta\mathrm{NLL}_{\ell}
\Delta\mathrm{WM}_{\ell}
}{
\sum_{\ell}
\Delta\mathrm{NLL}_{\ell}^{2}
}.
\label{eq:wm-cost-slope}
\end{equation}

Here, $\Delta\mathrm{WM}_{\ell}$ denotes the decline in
working-memory performance and $\Delta\mathrm{NLL}_{\ell}$
denotes the increase in WikiText-2 NLL, both measured relative
to the corresponding unmodified model. A larger $\beta$
therefore indicates a greater working-memory impairment per
nat of language-modelling damage.

\subsection{Pairwise Statistical Comparisons}

To test whether intervention $A$ produces a greater
working-memory cost per nat than intervention $B$, we use
a one-sided exact sign test on the number of model--task pairs
for which $\beta_A>\beta_B$. Ties are counted against $A$.

We apply this test across all 30 model--task pairs (five models
and six tasks). Since
different tasks within a model share the same underlying
checkpoint, these comparisons are not fully independent;
consequently, the resulting $p$-values may be optimistic.

We also perform comparisons separately at the model level.
For this analysis, we compute the mean of the
standard-deviation-standardized slopes across tasks for
each intervention and model. We then apply the same
one-sided exact sign test across the five models. With
five observations, the minimum attainable one-sided
$p$-value is $1/32\approx0.031$.

\subsection{Results of Pairwise Comparisons}

Table~\ref{tab:wm-sign-test} gives the results. Head pruning
produces a greater working-memory cost per nat than FFN dropout
in 28 of 30 model--task pairs ($p=4.3\times10^{-7}$). The
residual-stream bottleneck likewise exceeds FFN dropout in 26 of
30 pairs ($p=3.0\times10^{-5}$). Finally, head pruning produces
a greater cost than the residual-stream bottleneck in 27 of 30
pairs ($p=4.2\times10^{-6}$).

All three orderings are also observed consistently in
the model-level comparisons (5/5 models, $p=0.031$).

\begin{table}[t]
\centering
\small
\begin{tabular}{lrrrr}
\toprule
 & \multicolumn{2}{c}{Model $\times$ task} & \multicolumn{2}{c}{Models} \\
\cmidrule(lr){2-3}\cmidrule(lr){4-5}
Hypothesis & wins & $p$ & wins & $p$ \\
\midrule
HP $>$ FFN & 28/30 & $4.3\times 10^{-7}$ & 5/5 & 0.031 \\
DP $>$ FFN & 26/30 & $3.0\times 10^{-5}$ & 5/5 & 0.031 \\
HP $>$ DP & 27/30 & $4.2\times 10^{-6}$ & 5/5 & 0.031 \\
\bottomrule
\end{tabular}
\caption{One-sided exact sign tests on the per-nat working-memory
cost. HP: head pruning; DP: residual-stream bottleneck
(down-projection); FFN: FFN dropout. \emph{Models}: mean of the
SD-standardized slopes over the six tasks.}
\label{tab:wm-sign-test}
\end{table}

%% file: appendix_stats_comprehension.tex
\section{Statistical Analysis of Comprehension Damage}
\label{app:comp-statistics}

This appendix details the tests of Section~\ref{sec:comprehension:selective}. They follow the procedure used for the WM tasks (Appendix~\ref{app:wm-statistics}).

\paragraph{Slopes.}
For each model and intervention, we fit the least-squares slope through the base model (Eq.~\ref{eq:wm-cost-slope}) of the accuracy drop against the WikiText-2 NLL rise over the strength levels, separately on each of the three WM sets, on the pooled WM sentences, and on the pooled non-WM sentences. Drops are in percentage points of accuracy and are pooled by items. Levels at which a run has collapsed (it gives the same answer on nearly every item, or fails the basic sentences), or at which either category is within 3 points of chance, are left out of the fit, since such a drop is capped by the floor rather than proportional to the damage. The \emph{WM cost} is the slope on the WM sentences; the \emph{selectivity} is the WM cost minus the slope on the non-WM sentences of the same model and intervention. Table~\ref{tab:comp-slopes} lists all slopes.

\paragraph{Sign tests.}
To test whether intervention $A$ has a larger WM cost (or selectivity) than intervention $B$, we use a one-sided exact sign test on the number of comparisons in which $A$'s value exceeds $B$'s; ties count against $A$. We run the test at two levels. At the level of \emph{cells}, a cell is one model and one of the three WM sets (15 cells); the WM cost of a cell is that set's slope, and its selectivity is that set's slope minus the slope on the pooled non-WM sentences. The three cells of a model share the same intervened checkpoints, so these $p$-values are optimistic. At the level of \emph{models}, we use the slopes on the pooled WM sentences (five comparisons; the smallest attainable one-sided $p$ is $1/32\approx0.031$).

\paragraph{Results.}
Table~\ref{tab:comp-sign-test} gives the results. Head pruning has a larger WM cost and a larger selectivity than FFN dropout in all 15 cells ($p=3.1\times10^{-5}$) and all five models ($p=0.031$), and the same holds against down-projection. Down-projection cannot be distinguished from FFN dropout: its WM cost is larger in 8 of 15 cells and 3 of 5 models ($p=0.50$), and its selectivity in 10 of 15 cells ($p=0.15$) and 4 of 5 models ($p=0.19$).

\begin{table}[t]
\centering
\scriptsize
\setlength{\tabcolsep}{3pt}
\resizebox{\columnwidth}{!}{%
\begin{tabular}{lrrrrrrrr}
\toprule
 & \multicolumn{4}{c}{WM cost} & \multicolumn{4}{c}{Selectivity} \\
\cmidrule(lr){2-5}\cmidrule(lr){6-9}
 & \multicolumn{2}{c}{cells} & \multicolumn{2}{c}{models} & \multicolumn{2}{c}{cells} & \multicolumn{2}{c}{models} \\
Hypothesis & wins & $p$ & wins & $p$ & wins & $p$ & wins & $p$ \\
\midrule
HP $>$ FFN & 15/15 & $3.1\times 10^{-5}$ & 5/5 & 0.031 & 15/15 & $3.1\times 10^{-5}$ & 5/5 & 0.031 \\
DP $>$ FFN & 8/15 & 0.500 & 3/5 & 0.500 & 10/15 & 0.151 & 4/5 & 0.188 \\
HP $>$ DP & 15/15 & $3.1\times 10^{-5}$ & 5/5 & 0.031 & 15/15 & $3.1\times 10^{-5}$ & 5/5 & 0.031 \\
\bottomrule
\end{tabular}}
\caption{One-sided exact sign tests on the per-nat comprehension slopes. \emph{Cells}: model $\times$ WM set (15); \emph{models}: pooled WM sentences (5). HP: head pruning; DP: down-projection; FFN: FFN dropout.}
\label{tab:comp-sign-test}
\end{table}

\begin{table*}[t]
\centering
\scriptsize
\begin{tabular}{llrrrrr}
\toprule
Sentences & & OLMo-2 7B & OLMo-2 13B & Qwen3 4B & Qwen3 8B & Qwen3 14B \\
\midrule
\multirow{3}{*}{Embedding depth} & HP & \textbf{13.3} & \textbf{6.0} & \textbf{7.7} & \textbf{8.7} & \textbf{10.4} \\
 & DP & 1.9 & 2.9 & 7.2 & 4.6 & 3.4 \\
 & FFN & 1.7 & 2.7 & 3.1 & 1.4 & 4.0 \\
\addlinespace
\multirow{3}{*}{Interference: \# NPs} & HP & \textbf{15.2} & \textbf{5.1} & \textbf{15.3} & \textbf{10.9} & \textbf{9.4} \\
 & DP & 0.9 & 1.8 & 5.8 & 4.8 & 1.7 \\
 & FFN & 2.2 & 2.3 & 3.5 & 7.1 & 5.0 \\
\addlinespace
\multirow{3}{*}{Interference: similarity} & HP & \textbf{16.8} & \textbf{9.2} & \textbf{10.3} & \textbf{9.8} & \textbf{12.9} \\
 & DP & 4.3 & 4.2 & 7.4 & 5.4 & 4.2 \\
 & FFN & 4.6 & 3.2 & 3.3 & 0.9 & 5.6 \\
\midrule
\multirow{3}{*}{All WM sentences (WM cost)} & HP & \textbf{14.9} & \textbf{7.0} & \textbf{10.0} & \textbf{9.5} & \textbf{11.1} \\
 & DP & 2.6 & 3.1 & 7.0 & 4.9 & 3.4 \\
 & FFN & 2.8 & 2.8 & 3.2 & 2.2 & 4.7 \\
\addlinespace
\multirow{3}{*}{Non-WM sentences} & HP & 4.1 & 2.0 & 0.3 & 4.5 & 2.6 \\
 & DP & 0.4 & 1.4 & 1.6 & 1.6 & 1.2 \\
 & FFN & 1.8 & 1.4 & 2.5 & 0.8 & 0.0 \\
\midrule
\multirow{3}{*}{Selectivity (WM $-$ non-WM)} & HP & \textbf{10.8} & \textbf{4.9} & \textbf{9.7} & \textbf{5.0} & \textbf{8.5} \\
 & DP & 2.2 & 1.8 & 5.4 & 3.3 & 2.2 \\
 & FFN & 1.0 & 1.4 & 0.7 & 1.4 & 4.7 \\
\bottomrule
\end{tabular}
\caption{Accuracy drop (percentage points) per 0.1 nat of WikiText-2 NLL rise: least-squares slope through the base model over the usable strength levels. Bold: largest value of the three interventions for that model and row.}
\label{tab:comp-slopes}
\end{table*}

%% file: appendix_human_analyses.tex
\section{Comparison with Human Data}
\label{app:human}

This appendix details the analyses summarized in Section~\ref{sec:analysis}.

\subsection{Human comprehension experiment}
\label{app:human-data}

\input{latex_figs/tab_human_conditions}

\paragraph{Setup.}
We collected comprehension answers on Prolific for 21 conditions from seven of our sets (Table~\ref{tab:human-conditions}): the three WM sets (embedding depth, similarity-based interference and the number of intervening NPs; 13 conditions) and four non-WM sets (it-clefts, pseudo-clefts, rare words and cataphora; 8 conditions). Each participant read two practice items and then a single test sentence, and answered one yes/no comprehension question about it, as in the model evaluation (Section~\ref{sec:comprehension:results}). This gives 840 items (40 per condition) and 8,069 answers, about 9 per item. Each set was run with a single question type, so the correct answer is the same for every item of a set: \emph{yes} for embedding depth and \emph{no} for the other six sets.

\paragraph{Results.}
Humans answer 68\% of the questions correctly: 61\% on the WM conditions and 81\% on the non-WM conditions. On the WM sentences, accuracy falls with load. On embedding depth, it falls from 97\% without embedding to 51\% on double center-embedding. On the number of NPs, it falls from 65\% with one NP to 52--57\% with more. On similarity-based interference, it stays between 45\% and 34\%, below chance throughout. The non-WM sets are easier (84--94\%), except for it-clefts.

Two properties of these data matter for the comparison with models. First, the human accuracies contain a response bias: humans are below chance only in conditions whose answer is \emph{no} (similarity, simple it-clefts), which suggests a tendency to answer \emph{yes}. Since each condition was tested with one answer only, this bias cannot be removed from the human data, and we keep human accuracy as it is. Second, the human data are reliable at the level of conditions but not of single items: the condition accuracies have a split-half reliability of 0.99, but with about 9 answers per item, item accuracies within a condition have a reliability of only 0.33.

\paragraph{Scoring the models.}
Our full material is balanced for the answer (Section~\ref{sec:comprehension:material}), but the human items are not, and our interventions shift the models' yes/no bias. With plain accuracy on the question humans saw, a model drifting toward \emph{no} would gain on six of the seven sets without understanding anything better. We therefore score the models with \emph{balanced accuracy}: every human item has a counterpart question on the same sentence with the opposite answer, and we average the model's accuracy over the two. A model that always gives the same answer scores 50\%. Balanced accuracy needs no threshold or fitted parameter, but it counts an added yes/no bias as error. Six cataphora items whose two questions have the same answer are left out, leaving 834 items.

The base models score 86--95\% overall, against 68\% for humans: 81--93\% on the WM conditions and 95--98\% on the non-WM conditions. They are near ceiling in most conditions where humans are not (Table~\ref{tab:human-conditions}); double center-embedding is the only condition where they are below humans (30--50\% against 51\%).

\paragraph{Uncertainty.}
Intervals come from 2,000 bootstrap replicates that resample items within each condition and redraw each item's human answers. All runs share the replicates, so differences between runs get paired intervals. These intervals do not cover the choice of base model, so we also report in how many of the five models an effect holds.

\paragraph{Comparing interventions at equal damage.}
The interventions raise the WikiText-2 NLL by different amounts (Figure~\ref{fig:nll-rise}). To compare them at equal language-modelling damage, we interpolate each measure linearly against the NLL rise of the four strength levels, with the base model at 0, and average it over the NLL range that the compared interventions share in that model. This is the normalization used in Figure~\ref{fig:human-summary}. It uses every strength level, including collapsed runs, which balanced accuracy can score.

\subsection{Gap to human accuracy}
\label{app:human-gap}

\input{latex_figs/tab_gap_closed_rmse}

For an intervened run $m$ of base model $b$,
\begin{align}
\mathrm{gap\ closed}(m, b) &= 1 - \frac{\mathrm{RMSE}_m}{\mathrm{RMSE}_b}, \label{eq:gap-closed-app}\\
\mathrm{RMSE}_x &= \sqrt{\frac{1}{C}\sum_{c=1}^{C} (h_c - x_c)^2}, \nonumber
\end{align}
where $h_c$ and $x_c$ are the human and model accuracies in condition $c$ and $C=21$. Gap closed is 0 for the base model, 1 for a run that matches human accuracy in every condition, and negative for a run further from humans than its base model. Because each run is compared with its own base model, all models are on the same scale.

Table~\ref{tab:gap-closed-rmse} gives the results per model. The base models are 26--35 points (RMSE) away from humans. In every model, the single run closest to humans among the 12 intervened runs is a head-pruning run ($\rho=0.5$ in four models, $\rho=0.25$ in OLMo-2 13B), in at least 97\% of the bootstrap replicates. It closes 40--61\% of the gap and brings the RMSE down to 12--20 points.
At equal NLL rise, head pruning closes more of the gap than FFN dropout in all five models (reliably in all five), and more than down-projection in all five (reliably in four). The same holds on the 13 WM conditions alone.

The advantage depends on how damage is matched (bottom rows of Table~\ref{tab:gap-closed-rmse}). Matched on balanced accuracy lost instead of NLL rise, head pruning remains ahead of both controls in all five models. Per nat (slope through the base model), it is ahead of FFN dropout in only 3 of 5 models, and at the same nominal strength in 4 of 5. Finally, the intervened models went through recovery training while the base models did not (Section~\ref{sec:setup:recovery}), so part of any difference from the base model may come from recovery training itself.

\subsection{Condition difficulty}
\label{app:human-difficulty}

\input{latex_figs/tab_condition_difficulty}
\input{latex_figs/fig_predict_human}

Gap closed rewards any change that moves accuracy toward the human level. To test whether a model also predicts \emph{which} conditions humans find hard, we compute the Pearson correlation between the model's balanced accuracies and the human accuracies over the 21 conditions.

The base models' correlation with humans is 0.20--0.51 (Table~\ref{tab:condition-difficulty}). In every model, the intervened run with the highest correlation is a head-pruning run (0.70--0.85). At equal NLL rise, head pruning raises the correlation more than FFN dropout and more than down-projection in four of the five models, reliably in each; in Qwen3 8B the order is reliably reversed, and down-projection raises the correlation most.

We also test whether the interventions help predict which \emph{sentences} humans get wrong (Figure~\ref{fig:predict-human}, bottom). Within a condition, we rank items by the model's log-odds of the correct answer on the question humans saw; since all items of a condition share the same answer, a yes/no bias is a constant shift there and does not change the ranking. The base models reach rank correlations of 0.16--0.23 with human item accuracy, against a noise ceiling of 0.57 (split-half correlation of the human answers, corrected with Spearman--Brown, square root). No intervention reliably raises this correlation in any model. The interventions therefore improve the prediction of condition difficulty, not of item difficulty.

The condition-level correlation rests on 21 points and is unstable for near-ceiling models, whose condition accuracies barely vary.

\subsection{Predicting reading times}
\label{app:rt}

\begin{table*}[t]
\centering
\scriptsize
\setlength{\tabcolsep}{4pt}
\begin{tabular}{@{}llllr@{}}
\toprule
Study & Method & Lang. & Classes (number of contrasts) & $n$ \\
\midrule
\citet{bartek2011search} & SPR, ET & en & long dependency (14) & 14 \\
\citet{boyce2020maze} & Maze, SPR & en & garden path (15) & 15 \\
\citet{frank2016cross} & SPR & nl & center embedding (1) & 1 \\
\citet{hahn2022resource} & Maze & en & center embedding (8) & 8 \\
\citet{huang2024large} (SAP) & SPR, ET & en & garden path (20), long dependency (5), grammaticality (4) & 29 \\
\citet{laurinavichyute2024agreement} & SPR & en & interference (8) & 8 \\
\citet{mertzen2023syntactic} & ET & en & interference (7) & 7 \\
\citet{paape2022estimating} & SPR & en & garden path (2) & 2 \\
\citet{prasad2021rapid} & SPR & en & garden path (1) & 1 \\
\citet{smith2021encoding} & SPR & en & interference (2), grammaticality (2) & 4 \\
\citet{swets2008underspecification} & SPR & en & garden path (1) & 1 \\
\citet{vani2021using} & Maze & en & long dependency (2) & 2 \\
\citet{vasishth2010short} & SPR & en & center embedding (5), interference (1) & 6 \\
\citet{vasishth2018statistical} & SPR, ET & de & long dependency (3) & 3 \\
\citet{wilcox2021targeted} & Maze & en & grammaticality (11), long dependency (6), garden path (2) & 19 \\
\midrule
Total & & & & 120 \\
\bottomrule
\end{tabular}
\caption{Reading-time datasets and the number of contrasts with a reliable human effect that each contributes. SPR: self-paced reading; ET: eye tracking; Maze: (interpolated) Maze task. The SAP benchmark contributes its self-paced reading, trial-level and eye-tracking data. WM classes: center embedding, interference, long dependency.}
\label{tab:rt-datasets}
\end{table*}

\input{latex_figs/fig_rt_base}

\paragraph{Material.}
We use 120 controlled reading-time contrasts with a reliable human effect (95\% interval excluding zero), drawn from 15 self-paced reading, eye-tracking and Maze studies (Table~\ref{tab:rt-datasets}). Each contrast compares a harder and an easier condition of the same items (e.g.\ an object relative clause against a subject relative clause) at a critical region. We take each contrast at its peak region, the region with the largest human effect. We group the contrasts into five classes. Three are WM classes: center embedding (14 contrasts), interference (18) and long dependencies (relative clauses and filler--gap dependencies, 30). Two are not: garden paths (41) and grammaticality violations (17).

\paragraph{From surprisal to reading time.}
For each model and contrast, we compute the difference in surprisal between the harder and the easier condition, at the critical region and its spillover. We convert this surprisal difference into a predicted slowdown in milliseconds with a linear link from surprisal to reading time fitted on natural reading data. For self-paced reading, the link is a regression of the Natural Stories reading times on surprisal, with word length and word frequency as controls; its surprisal coefficient is the number of milliseconds that one unit of surprisal adds. For Maze and eye tracking, whose time scales differ from self-paced reading, we fit the same regression on each dataset's own non-critical words. The link is fitted once per base model, and every intervened run uses the link of its base model rather than one refitted on its own surprisal. Two intervened runs of the same base model therefore predict different slowdowns only because they assign different surprisals.

\paragraph{Metric.}
We report the \emph{share of the human slowdown predicted}: the predicted slowdown divided by the absolute human slowdown, signed so that 1 is the full human effect, 0 no effect, and negative values an effect in the wrong direction. We average it over the contrasts of a class.

\paragraph{Base models.}
Surprisal predicts a small share of the human slowdown, and almost none of it on WM constructions (Figure~\ref{fig:rt-base}). The five base models predict 12--16\% of the slowdown on garden paths and grammaticality violations, but only about $-2$ to $+2\%$ on center embedding, interference and long dependencies. This agrees with earlier work that converted surprisal into milliseconds \citep{van2021single, huang2024large}: on the self-paced reading benchmark of \citet{huang2024large}, they report human effects 5 to 31 times larger than predicted, and for our base models the human effect is 6 to 30 times larger on the same constructions.

\paragraph{Intervened models.}
Figure~\ref{fig:rt-levels} shows the share at each strength level. The change that is specific to the WM interventions is on the eight embedding-depth contrasts of \citet{hahn2022resource}, which compare the matrix verb after two, one or no embedded clauses (\emph{The admission that the teacher who the principal liked annoyed the student \underline{was} only a malicious smear}). On the six missing-verb-phrase contrasts of \citet{vasishth2010short} and \citet{frank2016cross}, which compare a doubly embedded sentence with and without its second verb, no intervention moves the share. Unlike the comprehension analysis, the reading-time analysis uses every strength level: collapse is defined by the yes/no answers and need not affect surprisal.

%% file: latex_figs/tab_human_conditions.tex
\begin{table}[t]
\centering
\scriptsize
\setlength{\tabcolsep}{4pt}
\begin{tabular}{@{}llrr@{}}
\toprule
Set & Condition & Humans & Base models \\
\midrule
\multirow{5}{*}{Embedding depth} & none & 97 {\tiny[95, 99]} & 99--100 \\
 & subject rel. & 96 {\tiny[93, 98]} & 95--100 \\
 & double right-br. & 88 {\tiny[84, 92]} & 81--100 \\
 & object rel. & 71 {\tiny[65, 78]} & 79--100 \\
 & double center & 51 {\tiny[44, 59]} & 30--50 \\
\midrule
\multirow{4}{*}{Similarity} & 0 shared & 45 {\tiny[38, 52]} & 66--100 \\
 & 1 & 42 {\tiny[35, 50]} & 68--98 \\
 & 2 & 37 {\tiny[31, 44]} & 64--98 \\
 & 3 & 34 {\tiny[27, 41]} & 61--92 \\
\midrule
\multirow{4}{*}{\# NPs} & 1 NP & 65 {\tiny[58, 73]} & 95--100 \\
 & 2 & 52 {\tiny[44, 60]} & 98--100 \\
 & 3 & 57 {\tiny[49, 64]} & 95--100 \\
 & 4 & 52 {\tiny[44, 60]} & 94--99 \\
\midrule[0.8pt]
\multirow{2}{*}{It-cleft} & simple & 46 {\tiny[39, 53]} & 99--100 \\
 & it-cleft & 64 {\tiny[56, 71]} & 100--100 \\
\midrule
\multirow{2}{*}{Pseudo-cleft} & simple & 84 {\tiny[78, 89]} & 99--100 \\
 & pseudo-cleft & 92 {\tiny[87, 96]} & 98--100 \\
\midrule
\multirow{2}{*}{Rare words} & common & 94 {\tiny[90, 97]} & 81--94 \\
 & rare & 87 {\tiny[80, 92]} & 79--94 \\
\midrule
\multirow{2}{*}{Cataphora} & no cataphora & 90 {\tiny[85, 95]} & 97--100 \\
 & cataphora & 89 {\tiny[83, 94]} & 97--100 \\
\bottomrule
\end{tabular}
\caption{The 21 conditions of the human study, in percent. The correct answer to the probe participants saw is \emph{yes} for every embedding-depth item and \emph{no} for every item of the other sets. \emph{Humans}: accuracy, with 95\% bootstrap intervals over items and answers (40 items per condition, about 9 answers per item). \emph{Base models}: balanced accuracy of the five unmodified models (lowest--highest), on the same sentences. The first three sets (above the thick line) are the working-memory sets.}
\label{tab:human-conditions}
\end{table}

%% file: latex_figs/tab_gap_closed_rmse.tex
\begin{table*}[t]
\centering
\scriptsize
\setlength{\tabcolsep}{4pt}
\begin{tabular}{@{}lrlrrrrrrr@{}}
\toprule
 & Base & \multicolumn{4}{c}{Run closest to humans} & \multicolumn{2}{c}{HP $-$ control, 21 cond.} & \multicolumn{2}{c}{HP $-$ control, 13 WM cond.} \\
\cmidrule(lr){3-6}\cmidrule(lr){7-8}\cmidrule(lr){9-10}
Model & RMSE & Run & Gap closed & RMSE & HP top (\%) & FFN & DP & FFN & DP \\
\midrule
OLMo-2 7B & 34.7 & HP $\rho=0.5$ & 0.61 & 13.6 & 100 & \textbf{+0.35} & \textbf{+0.33} & \textbf{+0.34} & \textbf{+0.28} \\
OLMo-2 13B & 35.2 & HP $\rho=0.25$ & 0.55 & 15.7 & 97 & \textbf{+0.22} & \textbf{+0.13} & \textbf{+0.23} & \textbf{+0.12} \\
Qwen3 4B & 26.3 & HP $\rho=0.5$ & 0.54 & 12.1 & 100 & \textbf{+0.16} & \textbf{+0.15} & \textbf{+0.17} & \textbf{+0.14} \\
Qwen3 8B & 29.9 & HP $\rho=0.5$ & 0.50 & 14.9 & 100 & \textbf{+0.07} & +0.04 & \textbf{+0.06} & +0.02 \\
Qwen3 14B & 33.9 & HP $\rho=0.5$ & 0.40 & 20.2 & 100 & \textbf{+0.12} & \textbf{+0.14} & \textbf{+0.10} & \textbf{+0.16} \\
\midrule
\multicolumn{6}{@{}l}{HP ahead, equal NLL rise} & 5/5 (5) & 5/5 (4) & 5/5 (5) & 5/5 (4) \\
\multicolumn{6}{@{}l}{HP ahead, equal accuracy lost} & 5/5 (4) & 5/5 (4) & 5/5 (4) & 4/5 (3) \\
\multicolumn{6}{@{}l}{HP ahead, per nat} & 3/5 (3) & 5/5 (5) & 4/5 (3) & 5/5 (5) \\
\multicolumn{6}{@{}l}{HP ahead, same strength} & 4/5 (3) & 4/5 (3) & 4/5 (2) & 3/5 (3) \\
\bottomrule
\end{tabular}
\caption{Closing the gap to human accuracy (balanced accuracy). \emph{RMSE}: root-mean-square difference between model and human accuracy over the 21 conditions, in points, for the base model and for the run with the largest gap closed ($1-\mathrm{RMSE}_m/\mathrm{RMSE}_b$) among the 12 intervened runs. \emph{HP top}: share of 2,000 bootstrap replicates in which that run is a head-pruning run. Right: gap closed by head pruning minus gap closed by the control, each averaged over the WikiText-2 NLL range the two interventions share, on all 21 conditions and on the 13 working-memory conditions. Bold: 95\% paired bootstrap interval excludes 0. Bottom rows: number of models in which head pruning is ahead (in parentheses: reliably ahead) when damage is matched on NLL rise, on balanced accuracy lost, per nat (slope through the base model), or at the same strength $\rho$.}
\label{tab:gap-closed-rmse}
\end{table*}

%% file: latex_figs/tab_condition_difficulty.tex
\begin{table*}[t]
\centering
\scriptsize
\setlength{\tabcolsep}{4pt}
\begin{tabular}{@{}lrlrrrrrr@{}}
\toprule
 & Base & \multicolumn{2}{c}{Best run} & \multicolumn{3}{c}{Change at equal NLL rise} & \multicolumn{2}{c}{HP $-$ control} \\
\cmidrule(lr){3-4}\cmidrule(lr){5-7}\cmidrule(lr){8-9}
Model & $r$ & Run & $r$ & HP & DP & FFN & FFN & DP \\
\midrule
OLMo-2 7B & 0.20 & HP $\rho=0.5$ & 0.81 & +0.48 & +0.01 & +0.11 & \textbf{+0.36} & \textbf{+0.47} \\
OLMo-2 13B & 0.22 & HP $\rho=0.25$ & 0.72 & +0.30 & +0.24 & +0.02 & \textbf{+0.28} & \textbf{+0.06} \\
Qwen3 4B & 0.51 & HP $\rho=0.5$ & 0.85 & +0.17 & $-$0.01 & $-$0.03 & \textbf{+0.20} & \textbf{+0.18} \\
Qwen3 8B & 0.50 & HP $\rho=0.5$ & 0.72 & $-$0.04 & +0.09 & +0.05 & \textbf{$-$0.09} & \textbf{$-$0.21} \\
Qwen3 14B & 0.23 & HP $\rho=0.5$ & 0.70 & +0.40 & +0.24 & +0.22 & \textbf{+0.18} & \textbf{+0.16} \\
\bottomrule
\end{tabular}
\caption{Predicting condition difficulty: Pearson correlation $r$ between the model's and the humans' accuracies over the 21 conditions (balanced accuracy for the models). \emph{Best run}: the intervened run (of 12) with the highest $r$. \emph{Change at equal NLL rise}: change from the base model, averaged over the WikiText-2 NLL range that the intervention shares with its comparison (HP: the range shared with FFN dropout). \emph{HP $-$ control}: difference between the changes of head pruning and of the control over their shared range. Bold: 95\% paired bootstrap interval (over items) excludes 0.}
\label{tab:condition-difficulty}
\end{table*}

%% file: latex_figs/fig_predict_human.tex
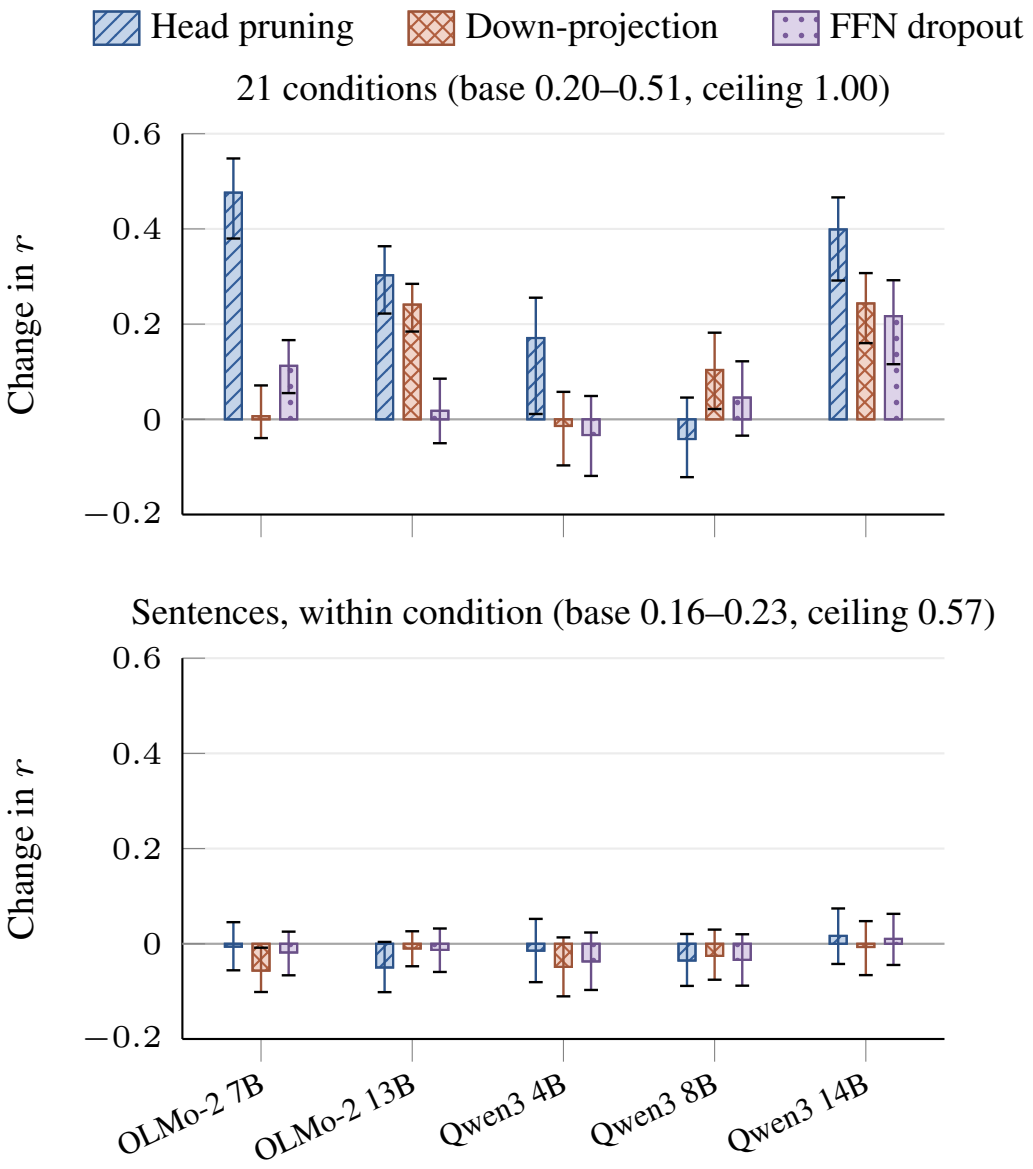
\begin{figure}[t]
\centering
\begin{tikzpicture}
\begin{groupplot}[group style={group size=1 by 2, vertical sep=0.95cm},
  ybar, /pgf/bar width=3.2pt, width=0.86\linewidth, height=4.1cm, enlarge x limits=0.13, ymin=-0.2, ymax=0.6,
  symbolic x coords={OLMo-2 7B,OLMo-2 13B,Qwen3 4B,Qwen3 8B,Qwen3 14B}, xtick=data,
  tick label style={font=\tiny}, xticklabel style={font=\tiny, rotate=25, anchor=north east, inner sep=1pt}, ylabel style={font=\scriptsize},
  title style={font=\scriptsize, yshift=-5pt},
  ylabel={Change in $r$}, axis lines*=left, ymajorgrids, grid style={gray!15},
  extra y ticks={0}, extra y tick labels={}, extra y tick style={ymajorgrids=true, major grid style={gray!70, line width=0.4pt}},
  legend style={font=\scriptsize, draw=none, legend columns=3, /tikz/every even column/.append style={column sep=8pt}},
  legend image code/.code={\draw[#1] (0cm,-0.1cm) rectangle (0.3cm,0.12cm);}]
\nextgroupplot[title={21 conditions (base 0.20--0.51, ceiling 1.00)}, xticklabels={}, legend to name=prlegend]
\addplot[wmbarHP, wmerr] coordinates {(OLMo-2 7B,0.4762) += (0,0.0718) -= (0,0.0964) (OLMo-2 13B,0.3027) += (0,0.0609) -= (0,0.0805) (Qwen3 4B,0.1708) += (0,0.0847) -= (0,0.1596) (Qwen3 8B,-0.0414) += (0,0.0871) -= (0,0.0801) (Qwen3 14B,0.3989) += (0,0.0673) -= (0,0.1073)};
\addlegendentry{Head pruning}
\addplot[wmbarDP, wmerr] coordinates {(OLMo-2 7B,0.0066) += (0,0.0646) -= (0,0.0460) (OLMo-2 13B,0.2410) += (0,0.0436) -= (0,0.0566) (Qwen3 4B,-0.0140) += (0,0.0717) -= (0,0.0828) (Qwen3 8B,0.1037) += (0,0.0783) -= (0,0.0821) (Qwen3 14B,0.2435) += (0,0.0637) -= (0,0.0834)};
\addlegendentry{Down-projection}
\addplot[wmbarFFN, wmerr] coordinates {(OLMo-2 7B,0.1124) += (0,0.0540) -= (0,0.0573) (OLMo-2 13B,0.0179) += (0,0.0675) -= (0,0.0681) (Qwen3 4B,-0.0330) += (0,0.0820) -= (0,0.0859) (Qwen3 8B,0.0457) += (0,0.0762) -= (0,0.0800) (Qwen3 14B,0.2168) += (0,0.0754) -= (0,0.1010)};
\addlegendentry{FFN dropout}
\nextgroupplot[title={Sentences, within condition (base 0.16--0.23, ceiling 0.57)}]
\addplot[wmbarHP, wmerr] coordinates {(OLMo-2 7B,-0.0061) += (0,0.0515) -= (0,0.0496) (OLMo-2 13B,-0.0498) += (0,0.0537) -= (0,0.0518) (Qwen3 4B,-0.0145) += (0,0.0668) -= (0,0.0661) (Qwen3 8B,-0.0352) += (0,0.0558) -= (0,0.0533) (Qwen3 14B,0.0166) += (0,0.0576) -= (0,0.0590)};
\addplot[wmbarDP, wmerr] coordinates {(OLMo-2 7B,-0.0564) += (0,0.0482) -= (0,0.0449) (OLMo-2 13B,-0.0099) += (0,0.0362) -= (0,0.0373) (Qwen3 4B,-0.0486) += (0,0.0620) -= (0,0.0618) (Qwen3 8B,-0.0254) += (0,0.0552) -= (0,0.0501) (Qwen3 14B,-0.0068) += (0,0.0544) -= (0,0.0590)};
\addplot[wmbarFFN, wmerr] coordinates {(OLMo-2 7B,-0.0183) += (0,0.0438) -= (0,0.0479) (OLMo-2 13B,-0.0129) += (0,0.0450) -= (0,0.0463) (Qwen3 4B,-0.0371) += (0,0.0608) -= (0,0.0599) (Qwen3 8B,-0.0338) += (0,0.0538) -= (0,0.0542) (Qwen3 14B,0.0103) += (0,0.0526) -= (0,0.0548)};
\end{groupplot}
\node[anchor=south] at ($(group c1r1.north)+(0,0.3cm)$) {\pgfplotslegendfromname{prlegend}};
\end{tikzpicture}
\caption{Change in how well the models predict human accuracy, at equal language-modelling damage: change from the base model of the correlation with human accuracy, averaged over the WikiText-2 NLL range that the three interventions share in each model. Top: Pearson correlation over the 21 condition accuracies. Bottom: rank correlation over sentences, with ranks taken within each condition. Both panels share the y axis. Error bars: 95\% paired bootstrap intervals over items.}
\label{fig:predict-human}
\end{figure}

%% file: latex_figs/fig_rt_base.tex
\begin{figure}[t]
\centering
\begin{tikzpicture}
\begin{axis}[
  ybar, bar width=2.6pt, width=0.93\linewidth, height=4.4cm, enlarge x limits=0.12,
  symbolic x coords={c0,c1,c2,c3,c4}, xtick=data,
  xticklabels={{Center\\emb.\\[-1pt]{\tiny $n=14$}},{Interfer-\\ence\\[-1pt]{\tiny $n=18$}},{Long\\dep.\\[-1pt]{\tiny $n=30$}},{Garden\\path\\[-1pt]{\tiny $n=41$}},{Gramm.\\violation\\[-1pt]{\tiny $n=17$}}},
  xticklabel style={align=center, font=\tiny}, tick label style={font=\tiny},
  ylabel={Share of human slowdown (\%)}, ylabel style={font=\scriptsize}, ymin=-4, ymax=19,
  axis lines*=left, ymajorgrids, grid style={gray!15},
  extra y ticks={0}, extra y tick labels={}, extra y tick style={ymajorgrids=true, major grid style={gray!70, line width=0.4pt}},
  legend style={font=\tiny, draw=none, legend columns=3, at={(0.5,1.02)}, anchor=south, /tikz/every even column/.append style={column sep=4pt}},
  legend image code/.code={\draw[#1] (0cm,-0.1cm) rectangle (0.25cm,0.1cm);}, clip=false,
]
\draw[gray!60, densely dashed] ([xshift=0.55cm]axis cs:c2,-4) -- ([xshift=0.55cm]axis cs:c2,19);
\addplot[draw=mOA!80!black, fill=mOA] coordinates {(c0,-1.54) (c1,2.35) (c2,-0.07) (c3,15.05) (c4,15.68)};
\addlegendentry{OLMo-2 7B}
\addplot[draw=mOB!80!black, fill=mOB] coordinates {(c0,-0.61) (c1,1.93) (c2,-1.27) (c3,14.04) (c4,13.11)};
\addlegendentry{OLMo-2 13B}
\addplot[draw=mQA!80!black, fill=mQA] coordinates {(c0,-0.87) (c1,2.00) (c2,-0.12) (c3,14.16) (c4,15.88)};
\addlegendentry{Qwen3 4B}
\addplot[draw=mQB!80!black, fill=mQB] coordinates {(c0,-1.26) (c1,0.41) (c2,2.21) (c3,13.38) (c4,13.92)};
\addlegendentry{Qwen3 8B}
\addplot[draw=mQC!80!black, fill=mQC] coordinates {(c0,-1.72) (c1,1.54) (c2,-1.99) (c3,13.33) (c4,12.10)};
\addlegendentry{Qwen3 14B}
\end{axis}
\end{tikzpicture}
\caption{How much of the human reading-time slowdown surprisal predicts, for the unmodified base models: predicted slowdown divided by the human slowdown, averaged over the contrasts of each construction class that have a reliable human effect ($n$, each at its peak region). Left of the dashed line: working-memory classes.}
\label{fig:rt-base}
\end{figure}
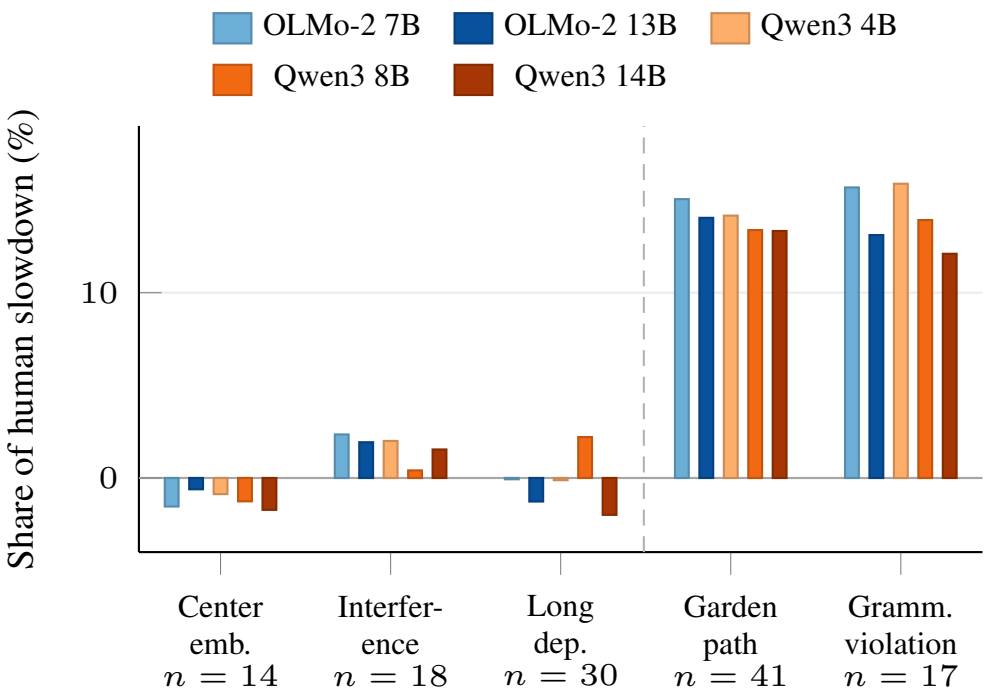

%% file: appendix_prompts.tex
\section{Prompts used}
\label{app:prompt_ise}

Figure \ref{fig:prompt_1} shows an example prompt with each system prompt. The other prompts differ in the order the examples within the prompt. All our prompts can be find in our codebase at \emph{Anonymised}.

\begin{figure*}
\colorbox{gray!10}{
\begin{minipage}{15cm}\rightskip=0pt plus 1fil 
\texttt{You are a linguistic experiment subject. You will be presented with a sentence, and will need to answer a reading comprehension question. You will need to select an option amongst the proposed answers.
 \\Here are a few examples of questions and relevant answers:
 \\
 \\The doctor that she called checked on the patient yesterday.
 \\
 \\Answer with Yes or No:
 \\Did she call the doctor?
 \\My answer is: Yes
 \\
 \\
 \\The sailor that John punished stayed in his room.
 \\
 \\Answer with Yes or No:
 \\Did John stay in his room?
 \\My answer is: No
 \\
 \\
 \\The professor that emailed the surgeon was stuck on a case.
 \\
 \\Answer with Yes or No:
 \\Did the surgeon email the professor?
 \\My answer is: No
 \\
 \\
 \\The driver that saved the cyclist went back home.
 \\
 \\Answer with Yes or No:
 \\Did the driver go back home?
 \\My answer is: Yes
 }
\end{minipage}}
\caption{Example of the first system prompt}
\label{fig:prompt_1}
\end{figure*}

\begin{figure*}
\colorbox{gray!10}{
\begin{minipage}{15cm}\rightskip=0pt plus 1fil 
    \texttt{You will answer a reading comprehension question about a sentence.
\\Here are a few examples of questions and correct answers:
\\
\\The singer that hired the guitarist arrived to the concert early.
\\
\\Answer with Yes or No:
\\Did the singer hire the guitarist?
\\My answer is: Yes
\\
\\
\\The doctor that the nurse called checked on the patient yesterday.
\\
\\Answer with Yes or No:
\\Did the nurse call the doctor?
\\My answer is: Yes
\\
\\
\\The professor that emailed Matt was stuck on a case.
\\
\\Answer with Yes or No:
\\Did Matt email the professor?
\\My answer is: No
\\
\\
\\The teacher that helped you graded the papers on the weekend.
\\
\\Answer with Yes or No:
\\Did you grade the papers?
\\My answer is: No
}
\end{minipage}}
\caption{Example of the second system prompts}
\label{fig:prompt_2}
\end{figure*}